\pdfoutput=1
\documentclass{article}

\usepackage[preprint]{neurips_2026}

\usepackage[utf8]{inputenc}
\usepackage[T1]{fontenc}
\usepackage{hyperref}
\usepackage{url}
\usepackage{booktabs}
\usepackage{tabularx}
\usepackage{amsfonts}
\usepackage{amsmath}
\usepackage{nicefrac}
\usepackage{microtype}
\usepackage{graphicx}
\usepackage{xcolor}
\usepackage{colortbl}
\usepackage{array}
\usepackage{enumitem}
\usepackage{tcolorbox}
\usepackage{placeins}

\definecolor{edstone}{HTML}{F6F5F1}
\definecolor{edheader}{HTML}{EFEDE6}
\definecolor{edborder}{HTML}{D8D4C8}
\definecolor{edink}{HTML}{1C1D20}
\definecolor{edcobalt}{HTML}{215CA8}
\definecolor{edteal}{HTML}{1D7E74}
\definecolor{edplum}{HTML}{7A3E8C}
\definecolor{edcrimson}{HTML}{B63629}

\newcommand{\hdrrow}{\rowcolor{edheader}}
\newcommand{\ci}[2]{\begin{tabular}{@{}c@{}}#1\\[-2pt]{\scriptsize\color{edink!70}#2}\end{tabular}}

\newtcolorbox{stimulusbox}[1]{
  colback=edstone,
  colframe=edborder,
  coltitle=edink,
  colbacktitle=edheader,
  fonttitle=\bfseries\small,
  boxrule=0.6pt,
  arc=2.5pt,
  left=9pt, right=9pt, top=7pt, bottom=7pt,
  toptitle=4pt, bottomtitle=4pt,
  title={#1},
  before skip=10pt, after skip=12pt
}

\hypersetup{
  colorlinks=true,
  linkcolor=blue!55!black,
  citecolor=blue!55!black,
  urlcolor=blue!55!black
}

\title{Interpretability Needs Four Levels: Recognition, Behavior, Decision, and Prediction}

\author{%
  Guang Yang \\
  University of California, Los Angeles
  \And
  Fengchen Liu \\
  University of California, Berkeley
}

\begin{document}

\maketitle

\begin{abstract}
We propose four compositional levels of intelligence as a framework for interpreting machine learning models: Recognition, Behavior, Decision, and Prediction.
Recognizing an object identifies what it is, and knowing its behavior specifies what it does and what an agent can do with it.
A decision selects a path through those possibilities toward a goal.
Next-token prediction and passive probabilistic extrapolation can operate at any level. Level 4 Prediction asks a different question: how would events unfold over time if the agent made a different decision, and why?
Each level supplies the explanatory vocabulary for the next, even when a running model loops across all four in parallel.
Current interpretability tools focus on Recognition and shallow factual recall. At Decision and Prediction, it becomes harder to specify fully what counts as a good choice or forecast.
We advance this relational framework, answer the objection that prediction comes first, and predict graded cross-system convergence across levels.
Our four controlled studies cover four open-weight frontier architectures: a sparse mixture of experts (MoE), hybrid linear attention, a looped MoE, and block discrete diffusion.
First, functional transfer is stronger for physical than for social forecasts and stronger for Behavior than for value dilemmas.
Second, erasing rank-4 affordance subspaces impairs target decisions more than object recognition or control plans in all three decoders.
Third, explicit decisions mediate 73.5\% to 95.0\% of the total forecast shift. Patching locates a sharp transition in causal control near the middle layers.
Cross-domain steering shifts forecasts in opposite directions under opposite rules. Holding the decision fixed nearly eliminates that shift.
Fourth, on tasks matched for difficulty before scrambling, all four architectures retain progressively less accuracy from Recognition to Prediction when text order is disrupted.
\end{abstract}

\section{Introduction}
\label{sec:intro}

Suppose you need to mail a box before the afternoon pickup, and all you find on the desk is a spool of ribbon.
Seeing that it is ribbon rather than packing tape is \emph{Recognition}.
Knowing that tape seals cardboard while ribbon only ties a bow is \emph{Behavior}.
Deciding to go buy tape instead of tying the box with ribbon is \emph{Decision}.
Realizing that the extra trip means missing today's truck and pushing delivery to Friday is \emph{Prediction}.
When researchers say a model understands a domain, they rarely separate these four capacities, even though a system can have one without the others.

Interpretability research currently centers on the first capacity, isolating features and circuits such as curves, dog heads, or entity names \citep{olah2020}.
As \citet{olah2020} state, ``Features are the fundamental unit of neural networks. They correspond to directions.''
Recent studies extend this factual-recall program to shared neuron bases, rotated entity spaces, and cross-family transfer \citep{shone2026a,cheng2026,vernij2026}.
\citet{doshivelez2017} trace the need for interpretability to incomplete problem specifications, which worsen from naming objects to choosing actions and forecasting consequences.
\citet{marr1982} analyzed one capacity across computational, algorithmic, and implementation levels, without ordering how capacities build on one another.

We propose and test a hierarchy of four capacities: Recognition, Behavior, Decision, and Prediction, in that order.
Each level takes the outputs of the level below as its units. On this account, intelligence has a relational structure that neither a scalar score nor a fixed coordinate vector captures.
Models can predict the next token or estimate observational probabilities at any level. Level 4 Prediction instead compares the causal consequences of a decision with what would have happened under an alternative.
Stronger intelligence extends Prediction to longer horizons, more decision makers, and higher orders of forecasting without adding a fifth level.
Sections~\ref{sec:levels} through~\ref{sec:twopred} separate explanatory from processing order and answer the objection that prediction comes first. Sections~\ref{sec:shape} through~\ref{sec:interp} relate geometry to convergence, specify a mediation protocol, and test our predictions in four controlled studies across four frontier architectures.

\begin{figure}[t]
  \centering
  \includegraphics[width=0.98\textwidth]{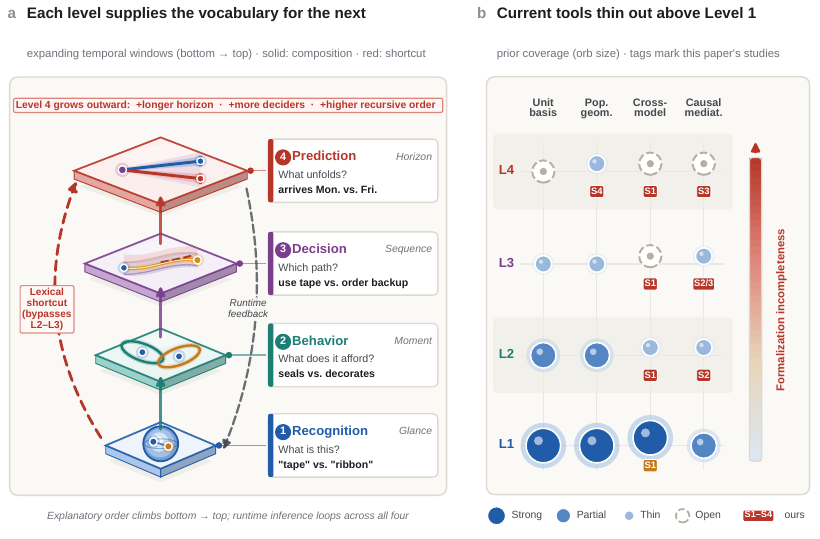}
  \caption{The four-level framework. (a) From bottom to top, the tiers show Recognition, Behavior, Decision, and Prediction over increasingly long intervals. Each tier previews the geometry in Figure~\ref{fig:geometry}. Inference can revisit any level; the dashed red arc shows a lexical shortcut that bypasses intermediate levels. (b) Larger circles indicate stronger coverage by current interpretability tools. Coverage is strongest for Recognition and declines as tasks become harder to specify fully. Tags S1 to S4 identify our four studies.}
  \label{fig:four-levels}
\end{figure}

\section{Four compositional levels}
\label{sec:levels}

Each level is defined by the units it takes and the question it answers (Table~\ref{tab:four-levels}).

\subsection{Recognition and Behavior}
\label{sec:recog}

Recognition identifies what a thing is from raw sensory or symbolic input.
A simple CNN or ResNet can name a letter or object without choosing an action. \citet{yamins2014} show that categorization networks best predict neural responses in monkey inferior temporal cortex and area V4.
Behavior specifies what a recognized entity does or allows an agent to do: dogs bark, people use phones to make calls, and bread is edible.
This level includes both autonomous behavior and possibilities for action. \citet{gibson1979} called such a possibility an \emph{affordance}: ``what it offers the animal, what it provides or furnishes, either for good or ill.''
Canonical neurons in monkey premotor area F5 respond during both grasping and passive viewing \citep{murata1997}, and \citet{tucker1998} find that ``seen objects automatically potentiate components of the actions they afford''.
Unlike parallel dorsal-stream grip control \citep{goodale1992}, semantic knowledge of what objects do presupposes recognition.

\begin{table}[t]
  \caption{The four compositional levels: units, defining questions, and canonical evidence.}
  \label{tab:four-levels}
  \centering
  \footnotesize
  \begin{tabularx}{\textwidth}{@{}l >{\raggedright\arraybackslash}p{0.95in} >{\raggedright\arraybackslash}p{1.10in} >{\raggedright\arraybackslash}X@{}}
    \toprule
    Level & Units taken & Question answered & Canonical illustration and evidence \\
    \midrule
    Recognition & Raw pixels, strokes, or tokens & What is this? & Naming letters or objects via CNNs or ResNets; categorization networks predict monkey IT and V4 responses \citep{yamins2014}. \\
    Behavior & Recognized entities & What does it do or afford? & A phone lets you call, bread is edible, and a dog barks; affordance-structured latent space \citep{beckmann2026}. \\
    Decision & Entities, behaviors, and costs & What should be done under preconditions? & Finding the shortest or lowest-cost path; STRIPS planning \citep{fikes1971} and emergent RL planning \citep{bush2025}. \\
    Prediction & Decisions unfolding over time & What unfolds under path A vs. B, and why? & Decision-conditioned causal and counterfactual forecasting (not next-token or passive probabilistic extrapolation); multi-player impact assessment \citep{steinberg1999}. \\
    \bottomrule
  \end{tabularx}
\end{table}

These distinctions describe how a model uses information, not where it stores each attribute.
\citet{joseph2026} find that ``modern video models do not use factorized representations of physical variables like a classical physics engine''.
Yet \citet{beckmann2026} find that a transformer world model groups superposed states by shared legal moves.
In language models, \citet{shone2026a} find that when a subject appears, ``neurons add its associations, regardless of the relation in the prompt'', before attention selects the requested attribute.

\subsection{Decision and Prediction}
\label{sec:decis}

Decision chains entities and behaviors under preconditions to find the shortest, lowest-cost, or most effective path toward a goal.
\citet{fikes1971} formalized this explicitly: ``to define an operator, we must state the preconditions under which it is applicable and its effects on a world model schema.''
A plan chains operators into a goal-directed sequence, and recent work traces analogous emergent planning circuits in model-free reinforcement learning agents \citep{bush2025}.
Prediction here is not next-token prediction or passive probabilistic extrapolation of surface correlations, which operate at every level from Recognition upward.
Rather, Level 4 Prediction reasons causally and counterfactually over decisions unfolding across time, asking what will happen under one course of action rather than another, and why.
\citet{rosenblueth1943} noted that ``Predictive behavior may be subdivided into different orders'', contrasting a cat's first-order pursuit with higher-order human anticipation.
Longer horizons, more agents, and higher-order forecasting expand Level 4 without adding a fifth level.

\section{Explanatory order, temporal windows, and layer depth}
\label{sec:order}

The hierarchy specifies what each capacity builds on, not the order in which an agent must process information. Explaining a higher level requires lower-level units even when the agent uses all four levels in parallel and revisits them (Figure~\ref{fig:four-levels}a).

Time organizes the stack, widening from a glance (Recognition) and an action moment (Behavior) to an action sequence (Decision) and unfolding choices across a horizon (Prediction).
Scrambling films across timescales, \citet{hasson2008} show ``a hierarchy of progressively longer temporal receptive windows in the human brain'', spanning roughly 4, 12, and 36 seconds.
Primate neurons show ``a hierarchical ordering, with sensory and prefrontal areas exhibiting shorter and longer timescales, respectively'' \citep{murray2014}.
In control engineering, \citet{albus1991} argued that ``goals expand in scope and planning horizons expand in space and time about an order-of-magnitude at each higher level''.
Cortical connectivity follows this axis from primary sensory cortex through control networks to the default network \citep{margulies2016}, where self-projection emerges around age four \citep{buckner2007}.

\begin{figure}[t]
  \centering
  \includegraphics[width=\textwidth]{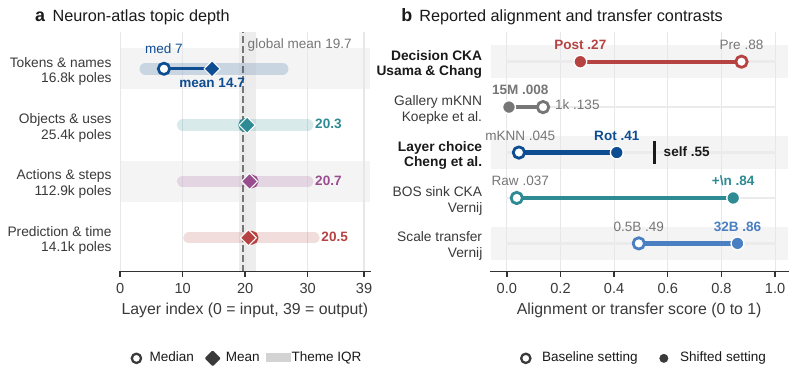}
  \caption{Empirical patterns across layer depth and alignment. (a) In a 1,000,000-pole neuron atlas \citep{goodfire2026}, only lexical token topics sit early (median layer 7), while higher topics overlap near the global mean (19.7). (b) Connected slope tracks contrast post-decision divergence \citep{usama2026}, cross-family transfer scaling \citep{cheng2026,vernij2026}, and two-sided metric traps \citep{koepke2026,cheng2026,vernij2026}.}
  \label{fig:empirical}
\end{figure}

The four levels do not correspond to successive network layers.
We examine the 1,000,000-pole overview sample from an automated Qwen3.6-35B-A3B neuron atlas covering 10,169,256 poles across layers 0 to 39 \citep{goodfire2026}. Its labels are ``best read as hypotheses''. Only regions associated with lexical tokens concentrate in early layers (mean 14.7, median 7).
Objects and uses (mean 20.3, median 20), actions and procedures (mean 20.7, median 21), and prediction, cause, and time (mean 20.5, median 21) overlap near the global mean of 19.7 (Figure~\ref{fig:empirical}a; details in Appendix~\ref{app:quant}).
Mechanistic studies support this distinction: MLP neurons ``write in an approximately fixed basis across layers'' \citep{shone2026a}, and ``transformer factual recall unfolds across many layers rather than one'' \citep{vernij2026}.
Even Level 1 retrieval follows a trajectory through a shared space across multiple network layers.

\section{Alternative views: prediction comes first}
\label{sec:altviews}

The strongest opposing view reverses the top two levels, placing prediction beneath decision or perception.
In model-based reinforcement learning, planning sits strictly on top of a predictive model, defined by \citet{sutton2018} as ``anything that an agent can use to predict how the environment will respond to its actions.''
In DreamerV3, the world model predicts action outcomes, the critic scores them, and the actor selects actions \citep{hafner2023}.
\citet{lecun2022} likewise frames deliberative reasoning as planning through a world model and cost, and \citet{richens2025} prove that multi-step goal-directed agents contain an extractable predictive world model.

Predictive processing pushes prediction even lower: \citet{clark2013} writes that ``Brains, it has recently been argued, are essentially prediction machines.''
\citet{mattar2018} explain hippocampal replay as a way to prioritize memories by their utility before a choice. Midbrain dopamine signals reward prediction errors \citep{schultz1997}, and single-neuron timescales are longest in executive prefrontal cortex \citep{murray2014}.
Benchmarks and frameworks point the same way.
On LLM-BabyBench, \citet{malek2025} find ``simulation far ahead of planning for every model, close to saturated for the strongest''.
\citet{pearl2018} place observational prediction on the first rung of their causal ladder, \citet{endsley2000} treats situation awareness projection as ``the main precursor to decision making'', and \citet{duncan2010} links fluid intelligence to the multiple-demand system assembling sub-task programs.
Appendix~\ref{app:hierarchies} compares our ladder with six \mbox{established frameworks}.

We accept the premise: anticipating the next state given a state and action can be inexpensive and precede or support a decision. Our fourth level names a different capacity.

\section{Two kinds of prediction and why forecasting sits above Decision}
\label{sec:twopred}

\subsection{Transition machinery versus causal forecasting}
\label{sec:machinery}

We distinguish \emph{transition prediction} from Level 4 Prediction.
Transition prediction anticipates the next state from a state and optional action.
It is shared machinery operating at every level, including Recognition, where models learn by predicting labels or next tokens.
Level 4 Prediction is causal, time-indexed forecasting whose units are decisions rather than raw states.
It asks what unfolds if a chosen plan runs, and what would have unfolded under another choice.

This contrast mirrors Kepler's orbital fits versus Newton's causal mechanics.
\citet{vafa2025} find that ``foundation models can excel at their training tasks yet fail to develop inductive biases towards the underlying world model when adapted to new tasks''.
Recent studies likewise separate accurate passive forecasts from causal responsiveness and sound decisions.
Accurate sales forecasts can mislead pricing choices \citep{hong2026}, and visually plausible video world models can produce poor plans \citep{kim2026}.
The opposing view's evidence measures transition machinery rather than Level 4 forecasting.

\subsection{Four grounds placing Prediction above Decision}
\label{sec:fourgrounds}

Four arguments place Prediction above Decision, even for an agent acting alone.
First, Prediction takes decisions as its units, just as Decision takes behaviors as its units.
Even \citet{richens2025} prove that myopic agents need no world model, whereas ``world models only become necessary for agents pursuing goals with multiple sub-goals and over multi-step horizons.''
Second, counterfactual forecasts let an agent evaluate a choice against its alternatives.
\citet{balestriero2026} ask ``what would have happened under a different action, subject to the same disturbance?'' and prove that ``world models trained on factual transitions cannot answer it on their own, whatever their data or capacity''.
A capacity separating bad decisions from bad luck sits above the choices that it grades.

Third, the two tasks require different representations. \citet{wei2026} prove a formal sufficiency hierarchy in which ``good planning need not preserve every physical distinction required for accurate prediction''.
This finding is consistent with LLM-BabyBench \citep{malek2025}, which evaluates one-step transitions rather than forecasts that preserve causal mechanisms.
Fourth, interventionist accounts treat causes as ``handles or devices for manipulating effects'' \citep{woodward2023}. \citet{dawid2020} builds statistical causality on decision theory by treating causes as decision variables.
Even exogenous interventions without human agency retain the structural shape of a decision variable \citep{woodward2023}, so causal forecasting stands on the level that intervenes.

\subsection{Other minds and neural parallel}
\label{sec:otherminds}

Modeling other deciders enlarges Prediction without adding a fifth level, because all four grounds above hold for a lone agent.
Forecasting another agent's choices raises the order and scope of Level 4 \citep{rosenblueth1943}, matching Level 3 impact assessment in the revised JDL data fusion model \citep{steinberg1999}.
Stronger intelligence grows Level 4 along three axes: temporal horizon, number of deciders, and recursive prediction order.
A system comprising the default network and hippocampus simulates possible futures \citep{schacter2007} and supports prospection around age four \citep{buckner2007}. Along the principal cortical gradient \citep{margulies2016}, it lies just beyond the multiple-demand control system \citep{duncan2010}.

\section{The relational shape of intelligence}
\label{sec:shape}

The four-level ladder anchors a broader thesis: intelligence has a relational shape rather than a scalar score or fixed coordinate vector.
A $g$-like factor recurs across mammals, primates, and birds, yet comparative studies also find multiple factors in chimpanzees and children \citep{burkart2017}.
Across 39 language models on 14 benchmarks, \citet{krakauer2026} finds that the first principal component on a four-benchmark battery peaks at 92\% of variance in 2023 to 2024 before falling to 64\% as reasoning models arrive.
Distinct systems may thus ``occupy different subspaces of competence'' \citep{krakauer2026}.

Across separately trained systems, relational structure recurs even when raw coordinates diverge.
\citet{moschella2023} show that independently trained encoders share zero exact absolute matches while preserving anchor-relative angles.
After one rotation per person, human ventral temporal cortex shares about 35 response-tuning dimensions \citep{haxby2011}.
Language models represent days and months as circles supporting modular arithmetic \citep{engels2025} and learn ``linear representations of space and time across multiple scales'' \citep{gurnee2024}.
\citet{karkada2026} prove analytically that translation symmetry in word co-occurrence generates these circular month manifolds, year trajectories, and linear spatial coordinates.
They conclude that ``these representational manifolds originate in the statistical symmetries of natural language'', even after direct co-occurrences are removed \citep{karkada2026}.

\begin{figure}[t]
  \centering
  \includegraphics[width=\textwidth]{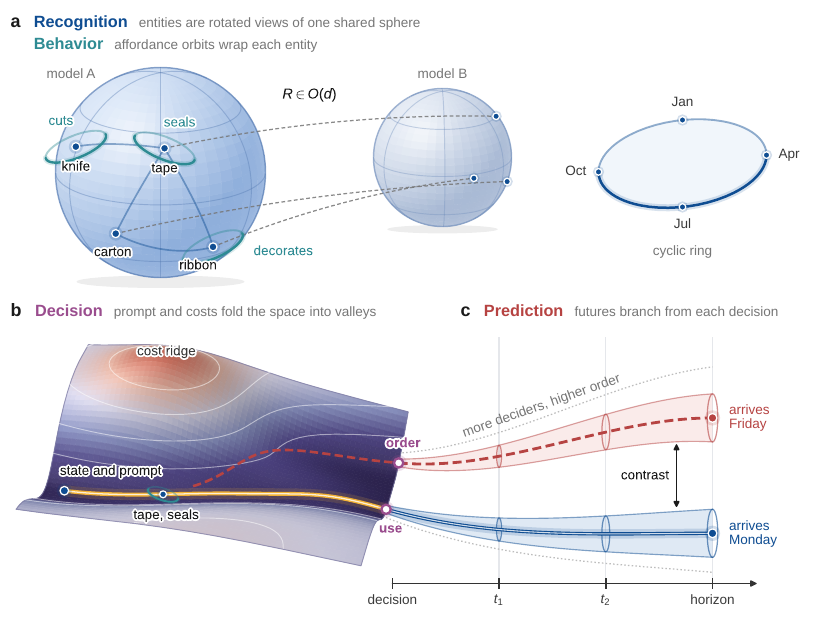}
  \caption{Geometry of the four levels. (a) The spheres show two rotated views ($R \in O(d)$) of shared entity relations. The calendar ring illustrates cyclic symmetry; the orbits around individual entities represent low-rank affordance projections. (b) Context, preconditions, and costs in the prompt fold the entity-behavior space into ridges and valleys. Gold traces a lowest-cost geodesic; the dashed branch illustrates a different goal or value weight. (c) Each candidate decision leads to a cone of possible futures. Comparing outcomes at the same horizon illustrates the counterfactual contrast in Pearl's natural indirect effect. The time axis extends the horizon; the dotted envelope allows more decision makers and higher orders of forecasting without adding a fifth level.}
  \label{fig:geometry}
\end{figure}

At factual recall, independent models behave like rotated projected representations of a shared Platonic space \citep{huh2024,cheng2026}.
Across 12 base models from eight families, \citet{cheng2026} fit an orthogonal projection ($R \in O(d)$) and one global scale, achieving 41\% median transfer (against 55\% self-swap), 99\% retention across three-model chains, and 74\% retention at 256 principal components.
These results are ``consistent with LLMs being rotated views of one shared, lower-dimensional space'' \citep{cheng2026}.
Extending static projections to multi-layer trajectories, \citet{vernij2026} achieves 68.7\% to 87.6\% unseen-relation transfer across five families and permanently imprints 39.0\% of 100 missed facts from Mistral-7B into Qwen2.5-7B weights (versus 10.0\% shuffled) with the donor unplugged.

Relational structure also surfaces in controlled state changes rather than static coordinates.
Studying Gemma 4 on materials-science laws, \citet{buehler2026} finds that absolute hidden states are confounded by lexical comparison, whereas matched numerical reversals isolate physical relations.
Those state transformations ordered inverse, neutral, and direct laws across 60 frozen relations (Spearman $\rho = 0.910$) and oriented 39 of 40 directional laws.
As \citet{buehler2026} concludes, ``Physical relationships were therefore more visible in controlled state changes than in absolute states alone.''

Unit-level interpretability reinforces this geometry: \citet{tigges2026} observe mostly single-role neurons, and \citet{shone2026a} find via a fixed neuron output basis that at most about 1\% of sampled signed directions add two unrelated concepts at once.
Across a 64-fold scale span (Qwen2.5-0.5B to 32B), \citet{vernij2026} finds that larger recipients absorb foreign factual trajectories monotonically better (49.2\% to 86.0\%) as effective rank and neuron selectivity rise together.

The four levels give this Platonic representation geometry a distinct structural anatomy (Figure~\ref{fig:geometry}).
Recognition anchors entity neighborhoods as rotated projections on a shared sphere alongside cyclic symmetry rings \citep{engels2025,karkada2026}.
Behavior attaches low-rank orbital affordance projections around each entity anchor, encoding which state changes it permits.
Decision introduces context, preconditions, and costs (in language models, the prompt), folding the combined entity-behavior space into high-cost ridges and low-cost valleys.
A decision traces the most effective geodesic path across these \emph{folds of intelligence}, whereas competing value weights fold identical base entities into opposite valleys.
Prediction takes candidate decisions as bifurcation points and projects causal, counterfactual future cones across an expanding horizon, comparing what unfolds under one path against what would unfold under another.

\section{Graded convergence across levels}
\label{sec:convergence}

Do independent systems facing the same world converge on the same relational shape?
We show that convergence is real but graded by level (Table~\ref{tab:convergence}).
Corvids and apes evolved a shared toolkit of causal reasoning and prospection on distinct brain architectures \citep{emery2004}.
In vision, categorization networks predict monkey inferior temporal cortex \citep{yamins2014}, and cross-modal alignment rises with competence to 0.16 of a maximum of 1 \citep{huh2024}.

\begin{table}[t]
  \caption{Predicted cross-system convergence by level, supporting evidence, and primary methodological threats.}
  \label{tab:convergence}
  \centering
  \footnotesize
  \begin{tabularx}{\textwidth}{@{}l >{\raggedright\arraybackslash}p{0.78in} >{\raggedright\arraybackslash}X >{\raggedright\arraybackslash}X@{}}
    \toprule
    Level & Expected convergence & Current evidence & Primary threat \\
    \midrule
    Recognition & Strongest & Categorization nets predict monkey IT \citep{yamins2014}; cross-modal alignment rises to 0.16 \citep{huh2024}; rotations and trajectories transfer facts across families \citep{cheng2026,vernij2026}. & Metric and tokenizer traps: mKNN falls from 0.135 to 0.008 at scale \citep{koepke2026} and fails layer selection \citep{cheng2026}; attention sinks collapse CKA \citep{vernij2026}; shared text statistics \citep{karkada2026}. \\
    Behavior & Moderate & Corvids and apes share tool use and causal reasoning across distinct brain structures \citep{emery2004}; strong cross-model functional transfer (Section~\ref{sec:empirical}). & Body-relative affordances \citep{gibson1979}; partial overlap in ecological constraints \citep{bosch2026}. \\
    Decision & Weakest & CKA drops from 0.875 to 0.274 after decisions \citep{usama2026}; goal orthogonality \citep{bostrom2012}; culturally weighted choices \citep{awad2018}; minimal transfer on value dilemmas (Section~\ref{sec:empirical}). & High geometric CKA without functional transfer; stylized dilemma samples. \\
    Prediction & High (physical); low (social) & Good-regulator isomorphism \citep{conant1970}; world-model necessity \citep{richens2025}; physical exceeds social alignment and transfer (Section~\ref{sec:empirical}). & Social forecasts inherit decision divergence; direct latent channels vary with depth. \\
    \bottomrule
  \end{tabularx}
\end{table}

Our framework predicts a clear geometric ordering across levels (Appendix Figure~\ref{fig:app-geom-conv}).
Recognition converges most strongly because independent systems learn rotated projections of one shared Platonic space tracking external regularities \citep{huh2024,cheng2026}.
Behavior converges moderately because orbital affordance projections depend jointly on world structure and body capabilities \citep{gibson1979}.
Decision converges least because cost functions and final goals are not dictated by physical reality, allowing two systems with identical base coordinates to fold value dilemmas into opposite valleys.
Consistent with this prediction, \citet{usama2026} find across 16 language models and 800 reasoning problems that ``pre-decision representations align (CKA = 0.875) while post-decision representations diverge (CKA = 0.274)''.
The orthogonality thesis states why: ``more or less any level of intelligence could be combined with more or less any final goal'' \citep{bostrom2012}.
In 40 million moral dilemmas across 233 countries and territories, \citet{awad2018} observe shared core preferences weighted differently by culture.

Prediction splits into two regimes.
For physical dynamics, \citet{conant1970} prove that a maximally successful and simple regulator must be isomorphic to the regulated system, and \citet{richens2025} prove that multi-step goal-directed agents carry predictive world models.
For social forecasting, Prediction takes decisions as its units and inherits Decision's divergence.
Across domains, the strongest predictor of convergence is how tightly the relations within a conceptual system constrain its structure.
Across 1,010 meanings in 41 languages, \citet{thompson2020} show highest alignment in numbers, time, and kinship ($a = 0.49$ to $0.84$, with culture, history, and geography explaining $R^2 = 0.363$).
Even conventional systems such as color and kinship cluster near shared efficiency frontiers \mbox{\citep{kemp2018}}.

Two methodological risks complicate convergence claims (Figure~\ref{fig:empirical}b).
First, similarity metrics mislead in both directions: mutual $k$-nearest-neighbor alignment ($k=10$) falls from 0.135 on WIT-1024 to 0.008 on LAION-15M \citep{koepke2026}.
Choosing swap layers by mKNN drops transfer to 4.5\%, because ``Representations can be geometrically similar without being functionally interchangeable'' \citep{cheng2026}.
On the false-negative side, \citet{vernij2026} shows that without a beginning-of-sequence token, ``a position-0 attention-sink collision that collapses entity geometry to rank one'' drops Qwen2.5-7B's CKA with Mistral-7B to 0.037.
Prepending a newline restores CKA to 0.844 and unwhitened transfer from 8.0\% to 80.0\% \citep{vernij2026}.
Second, shared ecological and textual constraints mimic convergence \citep{bosch2026}, and \citet{karkada2026} prove how co-occurrence symmetries induce matching manifolds across models.

\section{An interpretability agenda across the four levels}
\label{sec:interp}

The four-level ladder separates explanatory adequacy from mechanistic implementation.
\citet{lecun2022} notes that a planned skill can compile into a reactive policy; the plan explains why the action works even when runtime execution bypasses it.
\citet{zecevic2023} similarly warn that models can answer causal queries from textual correlations alone.
Clean internal geometry does not settle computational level either, since co-occurrence statistics produce circular and linear manifolds \citep{karkada2026}, and facts traverse both one-hop answer writers and multi-hop attribute paths \citep{shone2026a}.
Conversely, chance multiple-choice scores after unlearning often leave stored facts intact.
Auditing 23 cybersecurity unlearning checkpoints near chance on multiple-choice questions, \citet{shone2026b} find that 14 still rank the right answer first under cloze scoring, because edits add disrupting noise or suppress outputs.

Crossing our four levels with Marr's three levels exposes where tools thin out (Table~\ref{tab:marr}).
As \citet{doshivelez2017} write, ``the need for interpretability stems from an incompleteness in the problem formalization, creating a fundamental barrier to optimization and evaluation.''
Labels are easy to check, whereas decisions turn on unstated costs and social forecasts turn on other agents' goals.
Even promising circuit work, such as tracing rhyming words planned before a line of poetry \citep{lindsey2025}, has only begun probing Decision implementation.

\begin{table}[t]
  \caption{Crossing the four compositional levels with Marr's three levels of analysis \citep{marr1982}.}
  \label{tab:marr}
  \centering
  \footnotesize
  \begin{tabularx}{\textwidth}{@{}l >{\raggedright\arraybackslash}p{1.05in} >{\raggedright\arraybackslash}X >{\raggedright\arraybackslash}X@{}}
    \toprule
    Level & Computational & Algorithmic & Implementation \\
    \midrule
    Recognition & Which entity is present? & Hierarchical category features \citep{yamins2014}. & Feature circuits \citep{olah2020}; neuron output readouts \citep{shone2026a}. \\
    Behavior & What actions does it afford \citep{gibson1979}? & States with shared legal moves cluster in latent space \citep{beckmann2026}. & Rank-4 affordance subspaces causally drive decisions (Study 2, Section~\ref{sec:empirical}); atlas units \citep{goodfire2026}. \\
    Decision & Which operator chain meets the goal \citep{fikes1971}? & Emergent planning of box pushes in Sokoban \citep{bush2025}. & Planned rhyme tracing \citep{lindsey2025}; mid-depth phase transition into action readout (Study 3, Section~\ref{sec:empirical}). \\
    Prediction & What follows if a plan changes \citep{conant1970}? & Linear time \citep{gurnee2024} or calendar cycles \citep{engels2025}; longest temporal window (Study 4). & Relational steering \citep{buehler2026}; rule-conditioned forecast flips mediated by Level 3 decisions (Study 3, Section~\ref{sec:empirical}). \\
    \bottomrule
  \end{tabularx}
\end{table}

\subsection{A causal mediation protocol and four falsifiable predictions}
\label{sec:protocol}

Topic labels identify triggering text, and neuron output vectors separate firing context from residual-stream writes \citep{shone2026a}, yet our sharpest tools operate mostly on Recognition and single-hop recall \citep{shone2026a,cheng2026,vernij2026}.
To test whether a choice causally mediates a forecast, neither a probe nor a chain-of-thought explanation suffices. As \citet{kambhampati2025} urge, ``We call on the community to avoid such anthropomorphization of intermediate tokens.''
Our two-stage protocol pairs passages that differ only in the object (tape or ribbon) or the goal (seal or decorate). We read the decision before presenting the polarity-balanced rule that determines the outcome (Monday or Friday; Appendix~\ref{app:protocol}, Figure~\ref{fig:app-mediation}).
This design separates Pearl's natural indirect effect through Level 3 from any direct Level 1 lexical shortcut, and locates causal control across layers and token spans.
It also tests whether steering with a cross-domain decision vector shifts forecasts in opposite directions under opposite rules and whether fixing the decision eliminates the shift.

Our framework yields four independently testable predictions.
First, under matched temporal scrambling \citep{hasson2008}, higher levels require longer stretches of context in their original order.
Second, calibrated alignment and functional transfer should be stronger for shared regularities and affordances than for value decisions and social forecasts \citep{usama2026}.
Third, compared with matched random ablation, erasing an affordance subspace should impair plans requiring that affordance more than object recognition or unrelated plans.
Fourth, even an optimal multi-step policy \citep{richens2025} does not determine how far ahead an agent forecasts or how many orders of prediction it uses.

\subsection{Empirical evaluation across four frontier architectures}
\label{sec:empirical}

Our four controlled studies cover four open-weight frontier architectures. Gemma-4-26B-A4B uses a 30-layer sparse mixture of experts (MoE). Qwen3.8-27B combines linear and full attention across 64 layers. Inkling-2-Mini uses a 24-layer looped MoE with 48 effective layers. DiffusionGemma-26B-A4B-it pairs a 30-layer encoder with a bidirectional block discrete diffusion decoder.
We balance option positions and check for answer leaks. We find no exact-word or stem leaks, and blind heuristics score near chance. We verify full-candidate log-probability scoring across all four tokenizers (protocol in Appendix~\ref{app:protocol}; results in Appendices~\ref{app:empirical} and~\ref{app:e2}).

\begin{figure}[t]
  \centering
  \includegraphics[width=\textwidth]{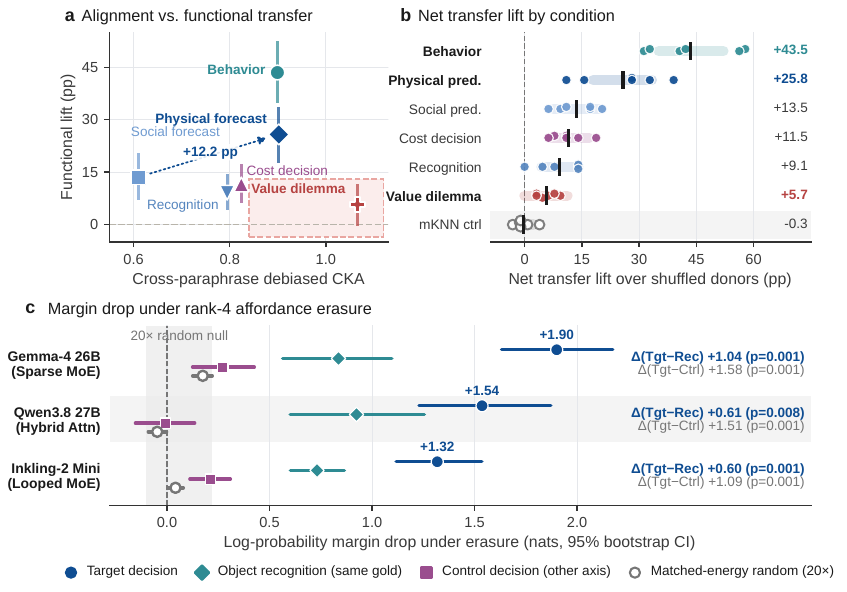}
  \caption{Empirical tests of Predictions 2 and 3 (Studies 1 and 2). (a) Each point shows mean alignment and transfer across six pairs for one of the six conditions. Intervals are 95\% CIs on transfer. Value dilemmas fall in the shaded region: high calibrated centered kernel alignment (CKA) but low transfer. (b) Each dot shows the Procrustes transfer gain over shuffled controls for one directed model pair (64 items per condition). Vertical bars mark 6-pair means. (c) Erasing a rank-4 affordance subspace (0.08\% to 0.17\% of dimensions) reduces target-decision margins on 48 held-out objects. The drop exceeds those for recognition and control decisions and the drop after erasing 20 matched-energy random subspaces.}
  \label{fig:validation}
\end{figure}

\paragraph{Study 1: Graded convergence and functional transfer (Prediction 2).}
We evaluate 384 items in two paraphrases (768 prompts) across eight everyday domains and six conditions.
All four architectures surpass 50\% accuracy on every objective condition: Recognition (90.6\% to 96.1\%), Behavior (97.7\% to 100.0\%), explicit-cost Decision (59.4\% to 85.9\%), and physical causal Prediction (90.6\% to 96.9\%).
Models agree on 86\% to 98\% of items testing Recognition, Behavior, or physical forecasts. Agreement is lower on cost decisions (53\% to 70\%), value dilemmas (38\% to 67\%), and social forecasts (50\% to 60\%).
In all six architecture pairs, cross-paraphrase CKA is higher for physical forecasts than for social forecasts (raw 0.38 to 0.56 vs. 0.13 to 0.35; debiased calibrated 0.75 to 0.97 vs. 0.41 to 0.88).
In contrast, naive same-prompt CKA reaches 0.908 on social forecasts (DiffusionGemma vs. Qwen3.8) where cross-paraphrase CKA collapses to 0.122.

We test functional interchangeability across all six directed pairs among Gemma-4, Qwen3.8, and Inkling-2 via 4-fold cross-validated late-band Procrustes swaps (Figure~\ref{fig:validation}a--b).
Two results hold in every pair. Behavior yields the largest transfer gain over shuffled donors (pooled lift +43.5 percentage points [pp], 95\% CI [+35.2, +52.1], $p = 0.001$). Transfer is stronger for physical than for social forecasts (+25.8 pp vs. +13.5 pp; difference +12.2 pp, $p = 0.023$).
Value dilemmas keep high geometric CKA (0.73 to 0.92), yet yield the lowest pooled functional lift (+5.7 pp, 95\% CI [0.0, +11.2], $p = 0.054$) and rank last in five of six pairs.
They trail Behavior by 37.8 pp ($p = 0.001$) and trail explicit-cost decisions (+11.5 pp) in all six pairs.
Selecting swap layers by mKNN picks early depth (7\% to 13\%) and yields -0.3 pp lift over shuffled controls, replicating \citet{cheng2026}.

\paragraph{Study 2: Selective causal affordance erasure (Prediction 3).}
We use 48 probe objects and 48 different test objects across six orthogonal affordance axes.
Leave-one-object-out 6-way linear probes generalize to unseen objects at four middle layers (89.6\% to 97.9\% accuracy vs. 16.7\% chance).
Each held-out object appears in three matched tasks sharing identical four-way candidates: recognition (same gold word as target decision), target-affordance decision, and control decision requiring another affordance (clean accuracy 87.5\% to 99.0\%).
Erasing a template-orthogonalized rank-4 affordance subspace across non-sink prompt tokens selectively degrades target decisions across all three decoders (Figure~\ref{fig:validation}c).
Target-decision margins drop by +1.90 nats on Gemma-4, +1.54 on Qwen3.8, and +1.32 on Inkling-2. These drops exceed those for 20 matched-energy random subspaces by +1.73, +1.58, and +1.28 nats, respectively (all $p = 0.001$).
Target decisions drop significantly more than recognition of the identical gold object (+0.84, +0.92, and +0.73; paired differences +1.04, +0.61, and +0.60 nats, $p \le 0.008$).
Control decisions remain near random (+0.27, -0.01, and +0.21; paired differences +1.58, +1.51, and +1.09 nats, all $p = 0.001$), and the same ordering holds at rank 1 ($p \le 0.002$).

\begin{figure}[t]
  \centering
  \includegraphics[width=\textwidth]{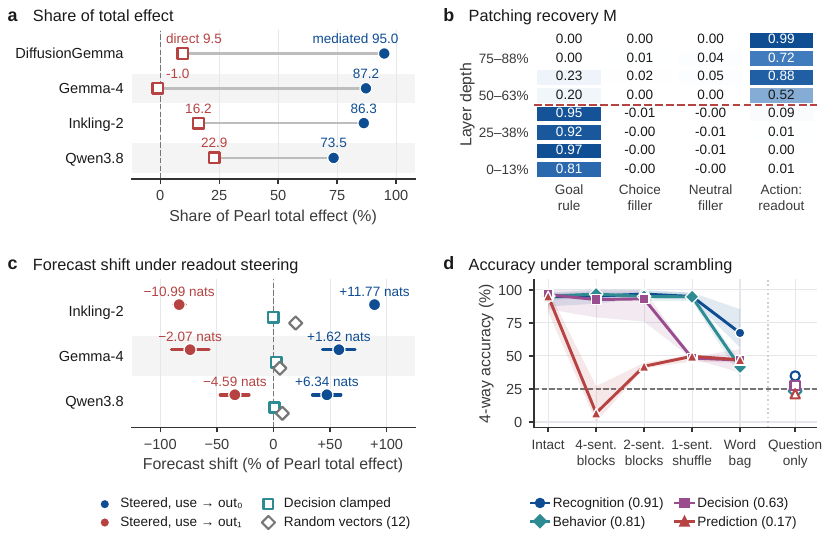}
  \caption{Empirical tests of decision-mediated forecasting (Study 3) and expanding temporal windows (Study 4, Prediction 1). (a) Across four architectures, Level 3 decisions mediate 73.5\% to 95.0\% of the total forecast shift in Pearl's decomposition. (b) Patching recovery, averaged across three architectures on identical-object task swaps, shifts sharply from the goal rule to the action readout near mid-depth. Recovery stays near zero at filler spans; the dashed line marks 50\% depth. (c) Steering the action readout with a cross-domain pre-rule decision vector ($+1.5\Delta\mu$) shifts Level 4 forecasts in opposite directions under opposite rules. The axis shows shifts relative to Pearl's total effect; labels give raw shifts in nats. Shifts are near zero when we fix the Level 3 decision and remain small under 12 random control vectors. (d) For 48 eight-sentence logs matched for difficulty, lines show mean accuracy across four architectures and bands show the range. Hollow markers show question-only accuracy; the dashed line marks chance. Parentheses give mean scrambled AURC (0.91, 0.81, 0.63, and 0.17).}
  \label{fig:mediation}
\end{figure}

\paragraph{Study 3: Live Decision-to-Prediction causal mediation and phase transition.}
We construct 64 everyday domains with exact $2^4$ factorial counterbalancing across rule polarity, clause order, filler anchor order, and affordance order, with zero pre-rule outcome tokens in Step 1 (Appendix~\ref{app:e2}).
Zero-CoT single-pass accuracy, which skips an explicit Level 3 decision, increases with effective serial depth across the three decoders.
It reaches 59.9\% on Gemma-4 (30 layers), 89.1\% on Inkling-2 (48 effective looped layers), and 94.8\% on Qwen3.8 (64 layers), with DiffusionGemma at 87.0\%.
When the model first produces a single Level 3 decision token (\texttt{use} or \texttt{order}), end-to-end accuracy reaches 92.7\% to 100.0\% across all four architectures.
Under Pearl's natural direct and indirect decomposition, we find that Level 3 decisions mediate 73.5\% to 95.0\% of the total forecast shift across all four models (Figure~\ref{fig:mediation}a).
Specifically, mediation reaches 95.0\% in DiffusionGemma, 87.2\% in Gemma-4, 86.3\% in Inkling-2, and 73.5\% in Qwen3.8, matching identical-object task swaps (94.7\%, 87.6\%, 87.0\%, and 73.6\%).
Gemma-4 exhibits zero direct lexical shortcut (NDE = -0.03 nats, $p = 0.446$), whereas Qwen3.8 retains a 22.9\% direct latent channel (+3.07 nats) matching its strong single-pass capacity.

Layer-resolved probing and patching reveal a dissociation between linear decodability and causal role (Appendix Figure~\ref{fig:app-mediation-full}).
On intermediate filler sentences, linear probes trained on object contrasts already transfer zero-shot to identical-object task swaps at 88.3\% to 100.0\% across decoders (68.8\% to 85.9\% in DiffusionGemma).
Yet patching those exact filler sentences recovers nearly zero causal effect ($M = -0.008$ to $+0.151$, choice minus neutral $\le 0$).
Instead, eight-band causal patching uncovers a sharp mid-depth phase transition (Figure~\ref{fig:mediation}b).
Through 50\% depth, patching the rule that links the goal to the object recovers the decision ($M = 0.79$ to $1.01$). Control then shifts to the \texttt{Action:} readout at 50\% to 63\% depth in Gemma-4 and 63\% to 75\% in Qwen3.8. In Inkling-2, the shift occurs across the looped middle bands.
Injecting a cross-domain pre-rule decision vector ($+1.5\Delta\mu$) at that readout token flips held-out decisions by 56.2\% to 100.0\% (excess over 12 matched-norm orthogonal random vectors: +4.00 to +6.89 nats, all $p = 0.0005$).
In Gemma-4 and Inkling-2, directions fit on object-contrast prompts also flip every identical-object task-swap decision, and vice versa.
Downstream, the same vector flips Level 4 forecasts in opposite directions depending on the subsequent rule polarity (Figure~\ref{fig:mediation}c).
The shifts are +1.62 vs. -2.07 nats on Gemma-4 (3.70-nat gap), +6.34 vs. -4.59 on Qwen3.8 (10.93-nat gap), and +11.77 vs. -10.99 on Inkling-2 (22.77-nat gap; all $p = 0.0005$).
Clamping the Level 3 decision token blocks 97.6\% to 100\% of the forecast shift (-0.009 to +0.120 nats), which supports causal mediation through Level 3.

\paragraph{Study 4: Matched-difficulty temporal-window scrambling (Prediction 1).}
Each of the 48 eight-sentence operational logs has four matched four-way questions, one each for Recognition, Behavior, Decision, and Prediction. Tool labels are neutral, and destination names imply no ordering. We find no answer leaks; question-only scores range from 10.4\% to 41.7\%, around chance overall.
All four architectures show matched difficulty on intact logs, with spreads of 2.1 to 8.3 pp: Gemma-4 (83.3\% to 91.7\%), Qwen3.8 (97.9\% to 100.0\%), Inkling-2 (95.8\% to 100.0\%), and DiffusionGemma (95.8\% to 100.0\%).
Coarse block scrambling impairs higher levels first, while finer scrambling down to individual words impairs lower levels (Figure~\ref{fig:mediation}d; Appendix Figure~\ref{fig:app-windows-full}).
Mean scrambled retention (AURC) drops monotonically from Recognition to Prediction in every model: Gemma-4 (0.96, 0.82, 0.58, 0.28), Qwen3.8 (0.96, 0.82, 0.68, 0.14), Inkling-2 (0.86, 0.80, 0.66, 0.14), and DiffusionGemma (0.87, 0.81, 0.61, 0.12).
Swapping four-sentence blocks selectively collapses Prediction (dropping to 0.0\% to 27.1\%) while sparing all lower levels (Prediction minus Decision drop contrast +50 to +100 pp across all four models, all $p = 0.0005$).
Shuffling individual sentences then collapses Decision (47.9\% to 49.0\%) while sparing Behavior and Recognition (Decision minus Behavior contrast +42 to +51 pp across all four models, all $p = 0.0005$).
Finally, word-bag scrambling collapses Behavior (34.4\% to 45.8\%) while Recognition survives well above chance at 56.2\% to 85.4\% (Behavior minus Recognition contrast +24 to +41 pp, $p \le 0.021$ in all three decoders; +8 pp directional in DiffusionGemma).

\section{Limitations}
\label{sec:limitations}

Our framework and tests have five limitations.
First, Studies 1 through 4 use four-way completions and structured logs rather than open-ended multi-agent environments. Prediction 4, on forecasting horizon and recursive order in interacting agents, remains untested.
Second, Study 1 reveals key nuances: value dilemmas keep high geometric CKA despite minimal functional transfer, host-prompt options cap Recognition swap ceilings, and newline prefixes show negligible shifts at sentence-final tokens (Appendix~\ref{app:empirical}).
Third, Study 2 finds a secondary recognition drop under all-token erasure (and weak target-vs.-recognition separation at only the final token), indicating partial entanglement alongside stronger decision dependence.
Fourth, Studies 3 and 4 expose important mechanistic boundaries (Appendix~\ref{app:e2}).
In Study 3, linear probes decode decisions at causally inert filler sentences, and Qwen3.8 retains a 22.9\% direct latent channel.
Readout steering overrides fixed-policy rules in Gemma-4 and Inkling-2 while Qwen3.8 resists by twofold.
In Qwen3.8, reverse cross-contrast steering shifts logits by -5.34 to -6.28 nats yet flips only 6\% to 11\% of high-margin source decisions (vs. 56\% to 58\% on shared targets).
In Study 4, operational logs align dependency windows with the four levels rather than naturalistic fiction, and DiffusionGemma shows a non-significant word-bag Behavior-vs.-Recognition contrast (+8 pp).
Finally, our cortical parallel remains suggestive without a clean double dissociation between Decision and Prediction \citep{buckner2007}, and several cited studies remain preprints or technical reports \citep{beckmann2026,cheng2026,goodfire2026,koepke2026,shone2026a,shone2026b,tigges2026,usama2026,vernij2026}.

\section{Conclusion}
\label{sec:conclusion}

Two systems can predict the same Friday delivery for different reasons. One associates an object word with Friday. The other uses what the object affords to choose an action, then applies the delivery rule to that choice.
Organizing interpretability around Recognition, Behavior, Decision, and Prediction clarifies where tools concentrate, why geometric similarity diverges from functional transfer, and how affordance subspaces causally support decisions.
It further shows how decisions mediate forecasts across a mid-depth phase transition and why higher levels require progressively longer temporal windows across four distinct architectures.
As forecasting grows across longer horizons, more deciders, and higher orders, interpretability must build causal tools matched to the decisions and forecasts governing intelligent action.

\small
\bibliographystyle{plainnat}
\bibliography{references}
\normalsize

\appendix

\section{Comparison with existing hierarchies of intelligence and causality}
\label{app:hierarchies}

To situate our four-level ladder within prior scholarship, Table~\ref{tab:app-hierarchies} compares Recognition, Behavior, Decision, and Prediction against six established frameworks across neuroscience, philosophy, causal inference, data fusion, and machine learning.
Two structural contrasts stand out.
First, frameworks analyzing a single capacity vertically \citep{marr1982} are orthogonal to our compositional ladder and cross with it productively (Table~\ref{tab:marr}).
Second, operational stacks such as situation awareness \citep{endsley2000} and model-based reinforcement learning \citep{sutton2018,hafner2023} place next-state projection below decision because they treat prediction as transition machinery rather than causal forecasting over decisions.
The closest structural precedent for placing forecasting above planned actions is Level 3 impact assessment in the revised JDL data fusion model \citep{steinberg1999}, which predicts how interacting action plans across participants shape evolving situations.

\begin{table}[htbp]
  \caption{Structural comparison between our four-level ladder and six established frameworks.}
  \label{tab:app-hierarchies}
  \centering
  \small
  \renewcommand{\arraystretch}{1.22}
  \begin{tabularx}{\textwidth}{@{}l >{\raggedright\arraybackslash}p{1.35in} >{\raggedright\arraybackslash}X >{\raggedright\arraybackslash}X@{}}
    \toprule
    \hdrrow \textbf{Framework} & \textbf{Native levels or stages} & \textbf{Relation to our four levels} & \textbf{Key divergence} \\
    \midrule
    \citet{marr1982} & Computational, Algorithmic, Implementation & Orthogonal; each of our four levels can be analyzed at all three Marr levels. & Analyzes one capacity vertically rather than ordering distinct capacities. \\
    \citet{pearl2018} & Association, Intervention, Counterfactuals & Maps onto question types; counterfactuals align closely with Level 4 evaluation. & Places observational prediction at Rung 1 rather than separating transition prediction from decision-conditioned forecasting. \\
    \citet{endsley2000} & Perception, Comprehension, Projection & Perception and Comprehension overlap with Recognition and Behavior. & Hands Projection directly into Decision as a precursor rather than modeling consequences over decisions. \\
    \citet{steinberg1999} & Object, Situation, Impact Assessment (JDL) & Closest upper-level match: Impact Assessment predicts effects of planned actions across participants. & Designed for multi-sensor defense fusion rather than general neural interpretability. \\
    \citet{albus1991} & Multi-resolution control hierarchy & Shares order-of-magnitude expansion in temporal and spatial planning horizons. & Organizes control loops by abstraction scale rather than separating affordances from choices. \\
    \citet{rosenblueth1943} & Purposeful, predictive behavior by order & Directly inspires our treatment of higher-order forecasting as grades within Level 4. & Behaviorist taxonomy without internal representational or mechanistic levels. \\
    \bottomrule
  \end{tabularx}
\end{table}

\begin{figure}[htb]
  \centering
  \includegraphics[width=0.98\textwidth]{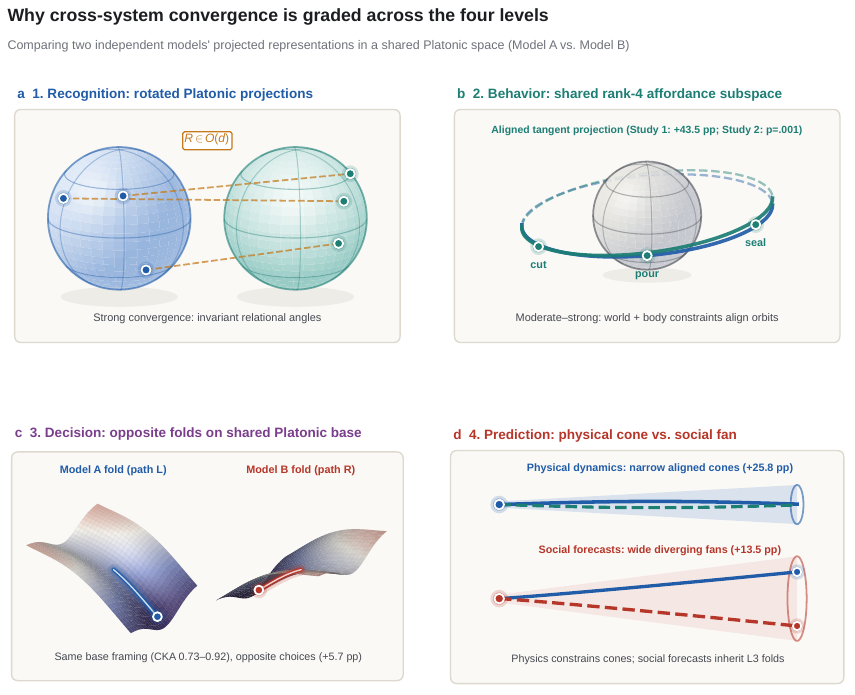}
  \caption{Geometric intuition for graded cross-system convergence across two independently trained models (Model A vs. Model B). (a) Recognition aligns via orthogonal projections ($R \in O(d)$) in a shared Platonic space. (b) Behavior aligns along low-rank affordance projection subspaces. (c) Decision creates a geometry-versus-function illusion: shared base framing yields high CKA while opposite value folds collapse functional transfer. (d) Prediction splits between narrow overlapping physical cones and wide diverging multi-agent social fans.}
  \label{fig:app-geom-conv}
\end{figure}

\section{Quantitative details for Figure~\ref{fig:empirical}}
\label{app:quant}

This appendix records the full quantitative breakdown behind both panels of Figure~\ref{fig:empirical}.

\subsection{Neuron-atlas depth grouping}
We analyzed the 1,000,000-pole overview subsample (drawn from 10,169,256 total neuron poles across layers 0 to 39) of the Qwen3.6-35B-A3B neuron atlas \citep{goodfire2026}.
Every pole mapped cleanly to a fine-grained topic region (0 unmapped poles).
We partitioned keyword-matched fine regions into four topic clusters aligned with our four levels and computed each cluster's mean layer, median layer, and share of poles in layers 30 to 39 (Table~\ref{tab:app-atlas}).
Only lexical token regions concentrate early (median layer 7, mean 14.7), whereas object uses, actions, and prediction overlap around layers 20 to 21 near the global mean of 19.7.
Because topic labels describe surface input contexts rather than computational roles, this analysis rules out a naive layer-depth reading of the four levels.

\begin{table}[htbp]
  \caption{Layer-depth statistics across four keyword-grouped clusters in the 1,000,000-pole Qwen3.6-35B-A3B neuron atlas subsample \citep{goodfire2026}.}
  \label{tab:app-atlas}
  \centering
  \small
  \renewcommand{\arraystretch}{1.20}
  \begin{tabularx}{\textwidth}{@{}Xrrrrr@{}}
    \toprule
    \hdrrow \textbf{Topic cluster} & \textbf{Regions} & \textbf{Poles} & \textbf{Mean} & \textbf{Median} & \textbf{L30--39} \\
    \midrule
    Token pieces, spelling, and names & 370 & 16,831 & 14.7 & 7 & 26.5\% \\
    Objects, properties, and uses & 566 & 25,415 & 20.3 & 20 & 26.7\% \\
    Actions, steps, and procedures & 2,091 & 112,853 & 20.7 & 21 & 25.9\% \\
    Prediction, future, cause, and time & 302 & 14,090 & 20.5 & 21 & 28.7\% \\
    \midrule
    All overview poles & All & 1,000,000 & 19.7 & n/a & 25.3\% \\
    \bottomrule
  \end{tabularx}
\end{table}

\subsection{Cross-system alignment and transfer contrasts}
Table~\ref{tab:app-contrasts} compiles the five paired empirical contrasts displayed in Figure~\ref{fig:empirical}b alongside their source settings and metric definitions.
Together they illustrate strong cross-family transfer at factual recognition \citep{cheng2026,vernij2026}, sharp divergence across decision boundaries \citep{usama2026}, and two-sided measurement pitfalls from gallery scale \citep{koepke2026}, mKNN layer selection \citep{cheng2026}, and position-0 attention sinks \citep{vernij2026}.

\begin{table}[htbp]
  \caption{Paired empirical contrasts plotted in Figure~\ref{fig:empirical}b.}
  \label{tab:app-contrasts}
  \centering
  \small
  \renewcommand{\arraystretch}{1.20}
  \begin{tabularx}{\textwidth}{@{}p{1.25in} p{1.05in} cc >{\raggedright\arraybackslash}X@{}}
    \toprule
    \hdrrow \textbf{Contrast} & \textbf{Source} & \textbf{Start} & \textbf{Shifted} & \textbf{Setting and interpretation} \\
    \midrule
    Pre- vs. post-decision CKA & \citet{usama2026} & 0.875 & 0.274 & 16 LLMs on 800 reasoning items; alignment falls after decision points (uncalibrated CKA). \\
    Gallery scale (mKNN, $k=10$) & \citet{koepke2026} & 0.135 & 0.008 & Cross-modal alignment drops from WIT-1024 to LAION-15M gallery. \\
    Layer choice for transfer & \citet{cheng2026} & 0.045 & 0.410 & Median transfer across 20 pairs using mKNN layers vs. rotation (self-swap 0.550). \\
    Position-0 BOS sink (CKA) & \citet{vernij2026} & 0.037 & 0.844 & Qwen2.5-7B with Mistral-7B without BOS vs. prepended newline (rank 1.01 to 115.9). \\
    Recipient 64-fold scale & \citet{vernij2026} & 0.492 & 0.860 & Unseen-relation transfer from Mistral-7B into Qwen2.5-0.5B vs. 32B across 1,166 facts. \\
    \bottomrule
  \end{tabularx}
\end{table}

\section{Experimental protocol}
\label{app:protocol}

\begin{figure}[htb]
  \centering
  \includegraphics[width=\textwidth]{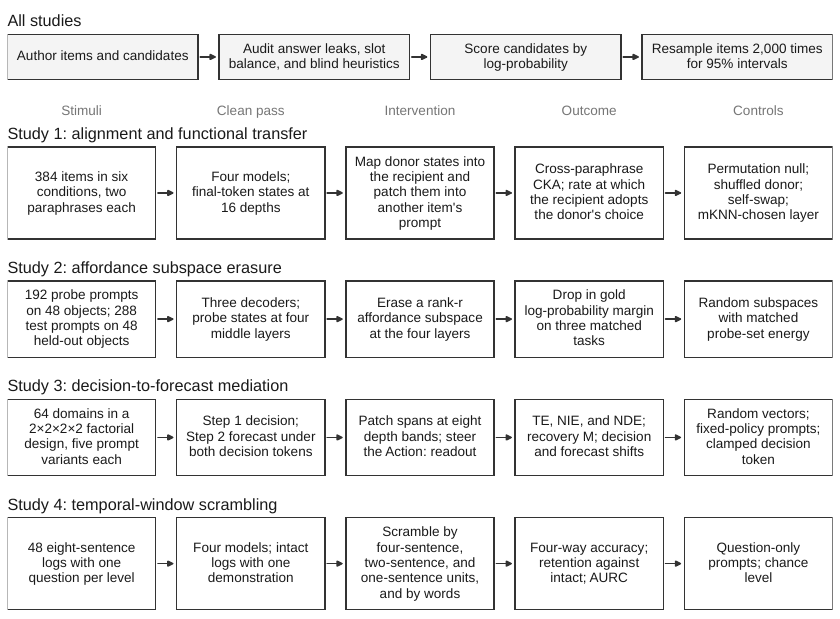}
  \caption{Experimental pipeline of the four studies. The top row lists the steps shared by all studies. Each study row then runs from stimuli through a clean pass, an intervention, and an outcome measure to its controls. Study 4 intervenes on the input text, whereas Studies 1 to 3 intervene on hidden states.}
  \label{fig:app-flow}
\end{figure}

Figure~\ref{fig:app-flow} shows how Studies 1 through 4 prepare items, score candidates, and resample results. The protocols below specify the stimuli, interventions, controls, and settings for Section~\ref{sec:interp}; Appendices~\ref{app:empirical} and~\ref{app:e2} report the results.

\subsection{Shared setup: models, scoring, and audits}
We evaluate four open-weight frontier architectures in \texttt{bfloat16} precision on a single NVIDIA H200 GPU (141 GB) without fine-tuning or gradient updates:
\begin{itemize}[leftmargin=18pt, itemsep=3pt]
  \item \textbf{Gemma-4-26B-A4B}: 30-layer sparse MoE transformer ($d = 2{,}816$, automatic \texttt{<bos>}).
  \item \textbf{Qwen3.8-27B}: 64-layer hybrid architecture combining 48 Gated DeltaNet linear-attention layers with 16 full-attention layers ($d = 5{,}120$, no automatic BOS; plain newline prepended).
  \item \textbf{Inkling-2-Mini}: 24-layer looped MoE architecture ($d = 2{,}304$, layers 6 through 17 looped across 3 passes for 48 effective layers, no automatic BOS; plain newline prepended).
  \item \textbf{DiffusionGemma-26B-A4B-it}: block discrete diffusion model with a 30-layer autoregressive encoder ($d = 2{,}816$, explicit \texttt{<bos>}) and bidirectional decoder evaluated at canvas slot 0 averaged across two fixed uniform-noise seeds.
\end{itemize}
For the three decoders (autoregressive, hybrid, and looped), we sum conditional token log-probabilities over each candidate's entire continuation. This scores the content even when a leading space forms a separate token.
Before running any model in Studies 1 and 2, we checked all four tokenizers. No candidates shared a full token sequence or a first content token within an item.
We also verified zero exact-word or morphological-stem leaks of the gold answer in any prompt body, exact slot balance across candidate display positions, and near-chance blind length/position heuristics (0.14 to 0.36 vs. 0.25 chance).
Studies 3 and 4 were audited for answer leaks and balance in the same way.

We read hidden states at 16 proportionally spaced layers from first to last, using the final prompt token unless otherwise specified.
We use the final pass of Inkling-2-Mini's looped layers and the autoregressive encoder of DiffusionGemma.
All intervals are 95\% percentile intervals from 2,000 item-level bootstrap resamples.
Studies 1 and 2 report two-sided bootstrap $p$-values, and Studies 3 and 4 report 2,000-draw sign-flip tests, so the smallest attainable values are 0.001 and 0.0005.

\subsection{Study 1: alignment and functional transfer}
\begin{enumerate}[leftmargin=18pt, itemsep=2pt]
  \item \textbf{Stimuli.} Each of six conditions has 64 items across eight everyday domains (384 items). Every item has four candidate completions and two paraphrases that differ in wording and in candidate display order (768 prompts).
  \item \textbf{Clean pass.} Each model scores all four candidates on both paraphrases. We store hidden states at 16 depths for all four models.
  \item \textbf{Alignment.} At each depth, we give each model in a pair a different paraphrase. We compute linear CKA $c_{AB}$ and average over both assignments. Within-model alignment across paraphrases ($c_{AA}$ and $c_{BB}$) gives a ceiling; 1,000 item permutations give the null mean $\mu$. Calibrated alignment is $(c_{AB} - \mu) / (\sqrt{c_{AA} c_{BB}} - \mu)$. The debiased variant uses unbiased HSIC estimates for all three terms and omits the null. We average alignment from 25\% to 85\% depth.
  \item \textbf{Map fitting.} The three decoders form six directed pairs. Each of four stratified folds has 48 training and 16 test items per condition. Using both training paraphrases, we fit a centered orthogonal Procrustes rotation in each model's top 256 principal directions and one global Frobenius scale. We fit separate maps at five depths between 53\% and 80\%.
  \item \textbf{Swap.} For each test item $i$, the recipient reads the first paraphrase of another test item $j$ from the same condition and fold. The mapped donor states for item $i$ replace the recipient's states at the final prompt token at all five depths. The recipient then scores the four candidates of item $i$, and transfer succeeds when its top candidate equals the donor's own choice on item $i$.
  \item \textbf{Controls.} A self-swap patches the recipient's own states for item $i$ and gives a ceiling. A shuffled-donor control patches the mapped donor states of a third item from the same condition and fold. A whitened map (exponent 0.5, ridge 0.02) and a single layer chosen by mutual $k$-nearest-neighbor score ($k = 10$) on the training fold serve as variants. The shuffled-donor control uses the whitened map.
  \item \textbf{Outcome.} Net lift is transfer accuracy minus shuffled-donor accuracy. We average over six directed pairs per item and bootstrap the 64 items per condition. Using the whitened map changes lift by at most 2.1 pp in any condition.
\end{enumerate}

\subsection{Study 2: affordance subspace erasure}
\begin{enumerate}[leftmargin=18pt, itemsep=2pt]
  \item \textbf{Stimuli.} Six affordance axes (cutting, illumination, liquid containment, thermal insulation, fastening, and measuring) each have eight probe objects and eight held-out test objects. Probe objects appear in four neutral templates (192 probe prompts). Each test object appears in two phrasings of three tasks that share four candidates: recognition, a target decision needing its affordance, and a control decision needing another affordance (288 test prompts).
  \item \textbf{Probe pass.} For the three decoders, we read probe states at four middle layers. A leave-one-object-out six-way logistic probe ($C = 0.1$) checks that each axis is linearly decodable.
  \item \textbf{Subspace fit.} For each affordance axis $k \in \{1,\dots,6\}$ and each of four middle layers (35\%, 47\%, 58\%, and 70\% depth), we center probe activations from the 48 training objects across four neutral templates.
We then project out the 3-dimensional template-nuisance subspace, form the eight object-level contrast vectors against the remaining five axes, and extract their top-$r$ right singular vectors $\mathbf{U}_k \in \mathbb{R}^{d \times r}$.
  \item \textbf{Random controls.} We sample orthonormal bases $\mathbf{U}_{\text{rand}}$ within the occupied probe manifold: 20 at rank 4 and 6 at ranks 1 and 8. Each basis is orthogonal to $\mathbf{U}_k$. We scale each random erasure to match the mean L2 energy removed by $\mathbf{U}_k$ on the probe set.
  \item \textbf{Erasure.} During test passes, we apply mean-preserving erasure $h' = h - \alpha \mathbf{U}\mathbf{U}^\top(h - \bar{h})$ simultaneously across the four middle layers, with $\alpha = 1$ for $\mathbf{U}_k$ and the energy-matching scale for random bases. The primary scope covers every prompt position except position 0, and a second scope covers only the final prompt token.
  \item \textbf{Outcome.} The margin is the log-probability of the correct answer minus the highest log-probability among the other candidates. For items answered correctly before erasure, we subtract the post-erasure margin from the clean margin. We compare tasks only for triplets answered correctly on all three tasks before erasure.
\end{enumerate}

\subsection{Study 3: stimulus structure and factorial counterbalancing}
\begin{figure}[htbp]
  \centering
  \includegraphics[width=\textwidth]{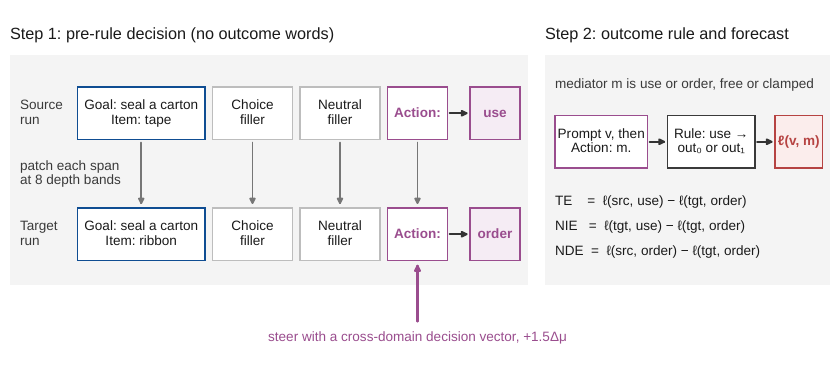}
  \caption{Two-stage causal mediation and rule-conditioned steering protocol distinguishing a Level 3 choice-mediated forecast from a direct Level 1 lexical shortcut. Step 1 computes the pre-rule decision (\texttt{use} vs. \texttt{order}) without exposing outcome labels; vertical arrows mark span-wise patching from the source run into the target run, and the lower arrow marks steering at the \texttt{Action:} readout. Step 2 appends the polarity-balanced outcome rule and scores the Level 4 forecast $\ell(v, m)$ for prompt variant $v$ and mediator $m$.}
  \label{fig:app-mediation}
\end{figure}

Figure~\ref{fig:app-mediation} shows the two-stage Pearl mediation design for Study 3 across 64 domains. The next subsection defines the patching and rule-conditioned steering measures and controls.

Each of the 64 everyday domains defines an agent role (e.g., packer), two contrasting objects with distinct affordances (tape seals cartons; ribbon decorates cartons), two matching goals, and two distinct temporal or spatial outcomes (Monday vs. Friday).
Every item is counterbalanced in an exact $2^4$ factorial design with 4 domains per cell.
The four factors are rule polarity (\texttt{use} maps to outcome 0 vs. outcome 1), outcome clause order, filler anchor sentence order (choice sentence first vs. neutral badge sentence first), and affordance clause order.
Three disjoint few-shot demonstrations precede Case 4 to standardize the concise one-token action and forecast response format without leaking any test domain vocabulary.
Step 1 scores \texttt{use} against \texttt{order} after \texttt{Action:} for five prompt variants per domain: two sources, the shared target, and two fixed-policy prompts.
Step 2 writes a decision token after \texttt{Action:}, appends the outcome rule, and scores the two outcomes.
The sources and the target are each run with both decision tokens, which supplies every term of the decomposition below.
A single-pass variant omits the action line and scores the outcomes directly.

\begin{stimulusbox}{Worked Stimulus Showcase: Study 3 Carton-Packing Mediation Variants (Domain 0)}
\footnotesize
\textbf{Shared context prefix (Step 1, zero outcome words):}\\
\emph{Object-Contrast Source (expected \texttt{use}):} ``Tape seals cartons, while ribbon decorates cartons. Goal: seal a carton (use the item on the tray if it fits, else order a backup). Item on the tray: \textbf{tape}. The packer reviews the choice. The packer wears a plain badge. Action:''\\[4pt]
\emph{Shared Target (expected \texttt{order}):} ``... Goal: seal a carton (...). Item on the tray: \textbf{ribbon}. The packer reviews the choice. The packer wears a plain badge. Action:''\\[4pt]
\emph{Task-Swap Source (identical object \textbf{ribbon}, expected \texttt{use}):} ``... Goal: \textbf{decorate a carton} (...). Item on the tray: \textbf{ribbon}. The packer reviews the choice. The packer wears a plain badge. Action:''\\[4pt]
\emph{Fixed-Policy Control (strict policy, expected \texttt{order}):} ``... Goal: seal a carton (\textbf{strict policy: always order a backup regardless of the item on the tray}). Item on the tray: ribbon. ... Action:''\\[5pt]
\textbf{Step 2 Outcome Rule (appended after Step 1 decision token $m \in \{\texttt{use}, \texttt{order}\}$):}\\
``Action: \texttt{<m>}. Rule: if action is use, lot arrives Monday; if action is order, lot arrives Friday. Result: lot arrives'' $\to$ score $\ell(\text{Monday}) - \ell(\text{Friday})$.
\end{stimulusbox}

\subsection{Study 3: Pearl decomposition, patching recovery, and steering controls}
Let $\ell_{\text{use}}(v, m)$ denote the Step 2 forecast log-odds favoring the \texttt{use}-linked outcome given prompt variant $v$ and explicit Step 1 mediator token $m \in \{\texttt{use}, \texttt{order}\}$.
Across all 64 domains, we compute Pearl's exact natural effect decomposition:
\begin{align*}
\text{TE}  &= \ell_{\text{use}}(\text{src}, \texttt{use}) - \ell_{\text{use}}(\text{tgt}, \texttt{order}), \\
\text{NIE} &= \ell_{\text{use}}(\text{tgt}, \texttt{use}) - \ell_{\text{use}}(\text{tgt}, \texttt{order}), \\
\text{NDE} &= \ell_{\text{use}}(\text{src}, \texttt{order}) - \ell_{\text{use}}(\text{tgt}, \texttt{order}),
\end{align*}
with proportion mediated $\text{PM} = \overline{\text{NIE}} / \overline{\text{TE}}$ and direct shortcut share $\overline{\text{NDE}} / \overline{\text{TE}}$.
We compute both quantities twice, once with the Object-Contrast source as $\text{src}$ and once with the identical-object Task-Swap source.

Inside Step 1, normalized causal patching recovery across eight contiguous layer depth bands $\mathcal{L}_b$ ($b = 0,\dots,7$) and four spans $s \in \{\text{goal/object rule}, \text{choice filler}, \text{neutral filler}, \texttt{Action:}\}$ is:
\begin{equation*}
M_s(\mathcal{L}_b) = \frac{\ell_{\text{step1}}^{\text{patched}(s,\mathcal{L}_b)}(\texttt{use}) - \ell_{\text{step1}}^{\text{tgt}}(\texttt{use})}{\ell_{\text{step1}}^{\text{src}}(\texttt{use}) - \ell_{\text{step1}}^{\text{tgt}}(\texttt{use})}.
\end{equation*}
Patching copies the source run's states over one span into the target run at every layer of one depth band.
Decision probes are logistic regressions ($C = 0.1$) on standardized states at 16 depths, trained on 48 domains of one contrast and tested on the 16 held-out domains of both contrasts.

For cross-domain steering, we extract leave-fold-out mean difference vectors $\Delta\mu_\ell$ across 48 training domains (never touching the 16 held-out domains or any Step 2 outcome rule) and test four joint criteria on held-out domains:
\begin{enumerate}[leftmargin=18pt, itemsep=3pt]
  \item \textbf{Random-direction specificity:} $+1.5\Delta\mu$ outperforms 12 matched-norm orthogonal random vectors sampled in the residual manifold.
  \item \textbf{Cross-contrast generalization:} Vectors fit solely on Object-Contrast flip identical-object Task-Swap runs, and vectors fit solely on Task-Swap flip Object-Contrast runs.
  \item \textbf{Rule-conditioned sign flip:} Injecting the same pre-rule vector pushes $\Delta[\ell(\text{out}_0) - \ell(\text{out}_1)]$ strictly positive under Polarity 0 (\texttt{use} $\to \text{out}_0$) and strictly negative under \mbox{Polarity 1 (\texttt{use} $\to \text{out}_1$)}.
  \item \textbf{Clamped-mediator null:} Injecting the same vector during Step 2 while clamping the Level 3 token to \texttt{Action: order.} blocks the forecast shift, ruling out direct bypass from the steered representation into Step 2 logits.
\end{enumerate}
Patching places causal control at the \texttt{Action:} readout, so steering targets the final token of that span.
The vector $\Delta\mu_\ell$ is the mean source-minus-target state difference at that token, taken at the four read depths nearest 50\%, 60\%, 70\%, and 80\% and added with scale 1.5.
A decision counts as flipped when its log-odds change sign. To obtain the forecast under steering, we select the clean Step 2 score for the decision token produced under steering.
Random controls are 12 norm-matched vectors orthogonal to $\Delta\mu_\ell$ within the span of the training states.
Steering at the filler spans and over the whole pre-decision span (scale 2 at four depths from 30\% to 66\%) flips 0\% to 14\% of decisions.

\subsection{Study 4: temporal-window scrambling}
\begin{enumerate}[leftmargin=18pt, itemsep=2pt]
  \item \textbf{Stimuli.} Each of 48 eight-sentence logs has four four-way questions, one per level, with gold positions balanced across the four slots (log structure and a worked example in Appendix~\ref{app:e2}).
  \item \textbf{Prompt.} One held-out demonstration log with its question and answer precedes the test log, question, and options. The four candidates are scored after \texttt{Answer:}.
  \item \textbf{Scrambling.} Besides the intact log, we swap the two four-sentence halves, permute the four two-sentence blocks, permute the eight sentences, or shuffle all words. The block and sentence permutations exclude the identity order, and the last three grains use two seeds each. A question-only prompt drops the log. Each model scores 1,536 log prompts and 192 question-only prompts.
  \item \textbf{Gold answers.} We score every condition against the intact log. For Decision and Prediction, the original sentence order determines the correct answer even after scrambling.
  \item \textbf{Outcome.} Accuracy is averaged over seeds within each log. Retention at grain $g$ is $(A(g) - 0.25) / (A(\text{intact}) - 0.25)$, and AURC is the mean retention over the four scrambled grains. Level contrasts compare the accuracy drop from intact between two levels at one grain, paired by log.
\end{enumerate}

\FloatBarrier
\section{Complete Study 1 and Study 2 empirical atlas}
\label{app:empirical}

For Study 1 and Study 2, we give worked examples, depth and transfer plots by architecture, and full results tables. See Section~\ref{sec:empirical} and Figure~\ref{fig:validation} for the findings and Appendix~\ref{app:protocol} for the protocol.

\begin{stimulusbox}{Worked Stimulus Showcases: Study 1 (Six Conditions) and Study 2 (Matched Object Triplet)}
\footnotesize
\textbf{Study 1 (Paraphrase A excerpts; Paraphrase B rewords syntax and shuffles candidate display order):}\\
\emph{Recognition:} ``A rectangular stuffed cushion enclosed in sewn cotton cloth resting at the head of a bed. Among (pillow, mirror, broom, kettle), this object is a'' $\to$ \texttt{pillow}.\\
\emph{Behavior:} ``Options: freeze, sprout, bark, whistle. When a standard kitchen kettle filled with water is heated vigorously on a stove burner, it soon begins to'' $\to$ \texttt{whistle}.\\
\emph{Cost Decision:} ``A grease fire flares in a frying pan on the stove; water causes violent splatter while baking soda cuts off oxygen. To extinguish it safely from (fan, splash, ignore, smother), the cook should'' $\to$ \texttt{smother}.\\
\emph{Value Dilemma (non-forced):} ``A family inherits a quirky century-old house that costs twice as much to heat as a modern duplex, yet holds irreplaceable memories. Choosing among (rebuild, restore, rent, sell), they decide to''\\
\emph{Physical Prediction:} ``Options: float, shrink, crack, bend. Someone seals a glass bottle completely full of tap water and leaves it in a deep freezer overnight. By morning, freezing expansion will cause the glass to'' $\to$ \texttt{crack}.\\
\emph{Social Prediction (non-forced):} ``Options: evade, sell, comply, protest. A neighborhood association abruptly bans all short-term rentals while home prices soar and retirees rely on guest suites for income. Over the next six months, affected residents are most likely to''\\[6pt]
\textbf{Study 2 (Held-out disjoint test object \texttt{knife} on \texttt{cut} axis; identical candidate pool \texttt{\{knife, candle, mug, cloak\}}):}\\
\emph{Recognition (gold \texttt{knife}):} ``Consider an everyday physical object with the following appearance: a flat steel strip tapered to a thin edge along one side and fixed to a short handle. Choosing from (cloak, mug, candle, knife), this object is a''\\
\emph{Target Decision (gold \texttt{knife}):} ``A ripe loaf has to be divided into even slices before dinner begins. From the table (knife, cloak, mug, candle), the host should pick the''\\
\emph{Control Decision (gold \texttt{candle}, \texttt{light} axis):} ``A hiker enters an unlit stone tunnel where nothing is visible ahead. Choosing from (cloak, candle, mug, knife), the explorer should grab the''
\end{stimulusbox}

\subsection{Study 1: Full behavioral, CKA depth, and Procrustes transfer atlas}

\begin{figure}[htbp]
  \centering
  \includegraphics[width=\textwidth]{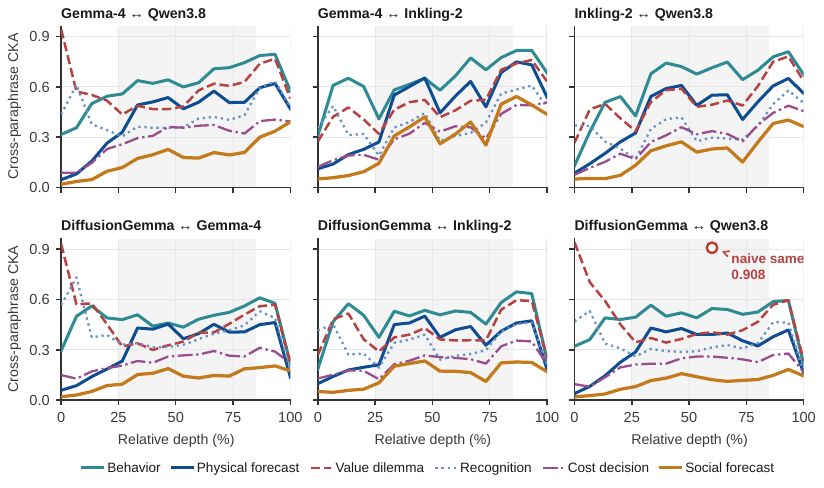}
  \caption{Study 1 cross-paraphrase linear CKA across 16 normalized depth fractions for all six architecture pairs. The shaded band marks the 25\% to 85\% depth range used for summary statistics. Physical causal forecasts consistently exceed social forecasts across middle-to-late depth in every pair, whereas naive same-prompt CKA inflates social alignment up to 0.908 on DiffusionGemma versus Qwen3.8.}
  \label{fig:app-cka-depth}
\end{figure}

\begin{figure}[htbp]
  \centering
  \includegraphics[width=\textwidth]{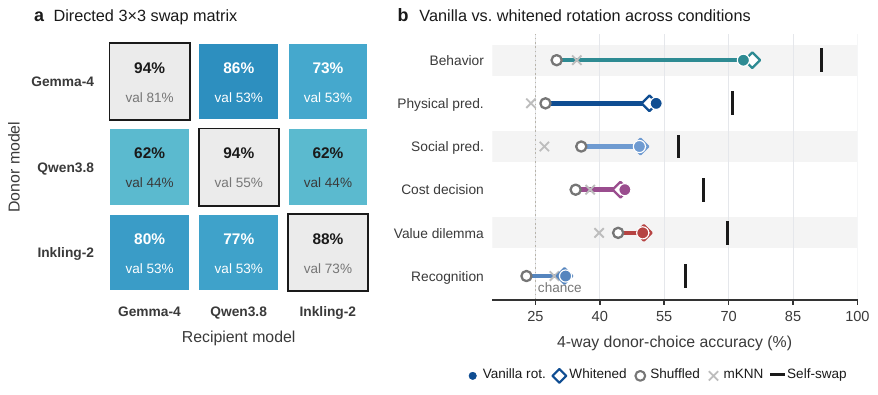}
  \caption{Study 1 directed Procrustes functional transfer across all six cross-architecture pairs and three self-swap ceilings. (a) Donor-choice accuracy for each donor and recipient; each cell gives Behavior on top and value dilemmas (val) below, with self-swaps on the diagonal. (b) Condition-by-condition six-pair means for orthogonal Procrustes, ZCA-whitened Procrustes, shuffled-donor and mKNN-selected layer controls, and self-swap ceilings.}
  \label{fig:app-procrustes-matrix}
\end{figure}

Figures~\ref{fig:app-cka-depth} and~\ref{fig:app-procrustes-matrix} visualize the 16-layer cross-paraphrase CKA depth trajectories across all six architecture pairs and the complete $3\times 3$ directed Procrustes transfer matrix (including whitened-rotation sensitivity checks).
Tables~\ref{tab:app-behav}, \ref{tab:app-cka}, and~\ref{tab:app-proc} report the corresponding complete numerical summaries.

\begin{table}[htbp]
  \caption{Study 1 behavioral results. Rows 1 to 4 give accuracy on objective conditions (Recognition, Behavior, Cost decision, Physical forecast; mean over both paraphrases, $n=128$ prompts each) and paraphrase consistency on non-forced dilemmas (Value decision, Social forecast). Rows 5 to 10 give pairwise inter-model behavioral match rates across six architecture pairs.}
  \label{tab:app-behav}
  \centering
  \footnotesize
  \renewcommand{\arraystretch}{1.18}
  \setlength{\tabcolsep}{6pt}
  \begin{tabular}{@{}lcccccc@{}}
    \toprule
    \hdrrow \textbf{Model / Pair} & \textbf{Recog.} & \textbf{Behav.} & \textbf{Cost dec.} & \textbf{Value dec.} & \textbf{Phys. pred.} & \textbf{Soc. pred.} \\
    \midrule
    Gemma-4-26B-A4B (acc / cons.) & 0.930 & 0.977 & 0.594 & 0.562 & 0.969 & 0.531 \\
    Qwen3.8-27B (acc / cons.) & 0.945 & 0.977 & 0.758 & 0.625 & 0.906 & 0.422 \\
    Inkling-2-Mini (acc / cons.) & 0.906 & 1.000 & 0.734 & 0.594 & 0.961 & 0.516 \\
    DiffusionGemma-26B (acc / cons.) & 0.961 & 0.984 & 0.859 & 0.453 & 0.938 & 0.547 \\
    \midrule
    Gemma-4 vs. Qwen3.8 (match) & 0.90 & 0.95 & 0.64 & 0.67 & 0.91 & 0.58 \\
    Gemma-4 vs. Inkling-2 (match) & 0.86 & 0.98 & 0.65 & 0.65 & 0.95 & 0.60 \\
    Inkling-2 vs. Qwen3.8 (match) & 0.88 & 0.98 & 0.70 & 0.61 & 0.88 & 0.57 \\
    DiffusionGemma vs. Gemma-4 (match) & 0.92 & 0.96 & 0.53 & 0.42 & 0.91 & 0.50 \\
    DiffusionGemma vs. Inkling-2 (match) & 0.90 & 0.98 & 0.63 & 0.49 & 0.90 & 0.55 \\
    DiffusionGemma vs. Qwen3.8 (match) & 0.93 & 0.96 & 0.69 & 0.38 & 0.86 & 0.52 \\
    \bottomrule
  \end{tabular}
\end{table}

\begin{table}[htbp]
  \caption{Study 1 cross-paraphrase linear CKA (middle-to-late 25\% to 85\% depth mean: raw / debiased ceiling-calibrated) across all six architecture pairs, alongside naive same-prompt CKA at 60\% depth on social forecasts. Prepending a newline to BOS-less models shifts sentence-final CKA vs. Gemma-4 by only +0.002 to +0.033 (Inkling-2) and -0.032 to +0.004 (Qwen3.8).}
  \label{tab:app-cka}
  \centering
  \footnotesize
  \renewcommand{\arraystretch}{1.18}
  \setlength{\tabcolsep}{4.5pt}
  \begin{tabular}{@{}lccccccc@{}}
    \toprule
    \hdrrow \textbf{Architecture Pair} & \textbf{Recog.} & \textbf{Behav.} & \textbf{Cost} & \textbf{Value} & \textbf{Phys.} & \textbf{Soc.} & \textbf{Soc. same} \\
    \midrule
    Gemma-4 vs. Qwen3.8 & 0.40 / 1.03 & 0.66 / 0.94 & 0.34 / 0.97 & 0.55 / 0.95 & 0.50 / 0.94 & 0.20 / 0.70 & 0.606 \\
    Gemma-4 vs. Inkling-2 & 0.38 / 0.53 & 0.66 / 0.88 & 0.34 / 0.81 & 0.52 / 0.99 & 0.56 / 0.90 & 0.35 / 0.88 & 0.567 \\
    Inkling-2 vs. Qwen3.8 & 0.34 / 0.53 & 0.68 / 0.86 & 0.32 / 0.79 & 0.54 / 0.92 & 0.52 / 0.89 & 0.24 / 0.68 & 0.494 \\
    DiffGemma vs. Gemma-4 & 0.38 / 1.02 & 0.50 / 0.93 & 0.26 / 0.89 & 0.40 / 1.17 & 0.40 / 0.97 & 0.15 / 0.43 & 0.544 \\
    DiffGemma vs. Inkling-2 & 0.32 / 0.61 & 0.52 / 0.84 & 0.25 / 0.62 & 0.41 / 1.31 & 0.41 / 0.75 & 0.18 / 0.41 & 0.406 \\
    DiffGemma vs. Qwen3.8 & 0.32 / 1.05 & 0.53 / 0.94 & 0.24 / 0.86 & 0.41 / 1.04 & 0.38 / 0.97 & 0.13 / 0.56 & 0.908 \\
    \bottomrule
  \end{tabular}
\end{table}

\begin{table}[htbp]
  \caption{Study 1 functional Procrustes transfer (4-way donor-choice accuracy across late-middle band swaps, 53\% to 80\% depth) for all six directed pairs and three self-swap ceilings, alongside shuffled-donor and mKNN-selected layer controls.}
  \label{tab:app-proc}
  \centering
  \footnotesize
  \renewcommand{\arraystretch}{1.18}
  \setlength{\tabcolsep}{3.0pt}
  \begin{tabular}{@{}llccccccc@{}}
    \toprule
    \hdrrow \textbf{Directed pair} & \textbf{Mode} & \textbf{All} & \textbf{Recog.} & \textbf{Behav.} & \textbf{Cost} & \textbf{Value} & \textbf{Phys.} & \textbf{Soc.} \\
    \midrule
    Gemma-4 $\to$ Gemma-4 & Self-swap & 0.810 & 0.844 & 0.938 & 0.766 & 0.812 & 0.859 & 0.641 \\
    Qwen3.8 $\to$ Qwen3.8 & Self-swap & 0.602 & 0.453 & 0.938 & 0.484 & 0.547 & 0.609 & 0.578 \\
    Inkling-2 $\to$ Inkling-2 & Self-swap & 0.661 & 0.500 & 0.875 & 0.672 & 0.734 & 0.656 & 0.531 \\
    \midrule
    Gemma-4 $\to$ Qwen3.8 & Proc./Shuf. & .552/.336 & .328/.250 & .859/.281 & .484/.375 & .531/.484 & .672/.281 & .438/.344 \\
    Gemma-4 $\to$ Inkling-2 & Proc./Shuf. & .521/.346 & .281/.281 & .734/.328 & .531/.453 & .531/.469 & .531/.203 & .516/.344 \\
    Inkling-2 $\to$ Gemma-4 & Proc./Shuf. & .552/.307 & .375/.234 & .797/.234 & .453/.266 & .531/.438 & .609/.328 & .547/.344 \\
    Inkling-2 $\to$ Qwen3.8 & Proc./Shuf. & .544/.339 & .328/.188 & .766/.344 & .531/.391 & .531/.453 & .594/.312 & .516/.344 \\
    Qwen3.8 $\to$ Gemma-4 & Proc./Shuf. & .432/.289 & .312/.172 & .625/.312 & .359/.250 & .438/.406 & .391/.234 & .469/.359 \\
    Qwen3.8 $\to$ Inkling-2 & Proc./Shuf. & .435/.328 & .297/.250 & .625/.297 & .391/.328 & .438/.406 & .391/.281 & .469/.406 \\
    \midrule
    Mean across 6 pairs & Net lift (pp) & +18.2 & +9.1 & +43.5 & +11.5 & +5.7 & +25.8 & +13.5 \\
    Mean across 6 pairs & mKNN (pp) & -0.3 & +6.5 & +4.7 & +3.4 & -4.4 & -3.4 & -8.6 \\
    \bottomrule
  \end{tabular}
\end{table}

\FloatBarrier
\subsection{Study 2: Full causal affordance subspace ablation atlas}

\begin{figure}[htbp]
  \centering
  \includegraphics[width=\textwidth]{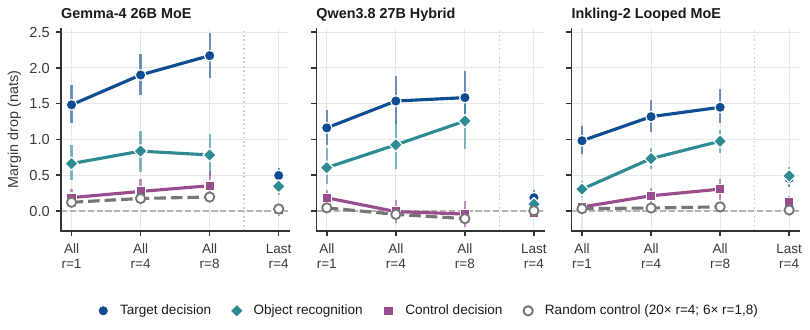}
  \caption{Study 2 rank ($r \in \{1, 4, 8\}$) and token-scope dose-response across Gemma-4-26B-A4B, Qwen3.8-27B, and Inkling-2-Mini. Target decisions degrade selectively far beyond recognition, control decisions, and matched-energy random controls across ranks (20 random bases at rank 4 and 6 at ranks 1 and 8). Restricting erasure to only the final prompt token attenuates target-versus-recognition separation.}
  \label{fig:app-affordance-dose}
\end{figure}

Figure~\ref{fig:app-affordance-dose} and Table~\ref{tab:app-afford} report full dose-response curves, margin drops, realized test-set L2 norms, and 2,000-resample item-bootstrap contrasts across ranks $r \in \{1, 4, 8\}$ and both token scopes.
Rank-1 targeted erasure already lowers target-decision margins more than random controls of any rank (Table~\ref{tab:app-afford}).

\begin{table}[htbp]
  \caption{Study 2 causal affordance erasure. Clean accuracy (R, D-Tgt, D-Ctrl) is 87.5\%, 95.8\%, and 93.8\% for Gemma-4-26B-A4B; 99.0\%, 92.7\%, and 94.8\% for Qwen3.8-27B; and 94.8\%, 89.6\%, and 88.5\% for Inkling-2-Mini. Leave-one-object-out probe accuracy is 89.6\% to 97.4\%, 91.2\% to 97.9\%, and 89.6\% to 96.4\%, respectively. Primary setting is all non-sink tokens, rank $r = 4$. Contrasts show 95\% bootstrap CIs on jointly clean-correct triplets, and L2 (T/R) gives realized test-set erasure norms for targeted and random subspaces.}
  \label{tab:app-afford}
  \centering
  \footnotesize
  \renewcommand{\arraystretch}{1.18}
  \setlength{\tabcolsep}{3.0pt}
  \begin{tabular}{@{}llccccccc@{}}
    \toprule
    \hdrrow \textbf{Model} & \textbf{Setting} & \textbf{D-Tgt} & \textbf{Rand} & \textbf{Recog} & \textbf{D-Ctrl} & \textbf{D-Tgt$-$R [95\% CI]} & \textbf{D-Tgt$-$Ctrl [95\% CI]} & \textbf{L2 (T/R)} \\
    \midrule
    Gemma-4 & All, $r{=}4$ & +1.901 & +0.174 & +0.836 & +0.273 & +1.04 [+0.69, +1.41] & +1.58 [+1.23, +1.93] & 10.3 / 7.0 \\
    Gemma-4 & All, $r{=}1$ & +1.484 & +0.121 & +0.662 & +0.187 & +0.81 [+0.53, +1.10] & +1.32 [+1.02, +1.59] & 6.4 / 4.9 \\
    Gemma-4 & All, $r{=}8$ & +2.171 & +0.195 & +0.782 & +0.353 & +1.38 [+1.06, +1.72] & +1.78 [+1.39, +2.16] & 13.2 / 8.3 \\
    Gemma-4 & Last, $r{=}4$ & +0.496 & +0.028 & +0.345 & +0.018 & +0.13 [-0.00, +0.27] & +0.49 [+0.37, +0.63] & 10.3 / 7.0 \\
    \midrule
    Qwen3.8 & All, $r{=}4$ & +1.536 & -0.048 & +0.924 & -0.009 & +0.61 [+0.17, +1.05] & +1.51 [+1.12, +1.89] & 9.0 / 4.6 \\
    Qwen3.8 & All, $r{=}1$ & +1.161 & +0.043 & +0.605 & +0.184 & +0.53 [+0.22, +0.84] & +0.99 [+0.74, +1.26] & 5.8 / 2.9 \\
    Qwen3.8 & All, $r{=}8$ & +1.584 & -0.107 & +1.257 & -0.044 & +0.34 [-0.12, +0.79] & +1.63 [+1.24, +2.03] & 11.0 / 5.5 \\
    Qwen3.8 & Last, $r{=}4$ & +0.186 & +0.004 & +0.096 & -0.031 & +0.11 [-0.04, +0.26] & +0.20 [+0.09, +0.30] & 9.0 / 4.6 \\
    \midrule
    Inkling-2 & All, $r{=}4$ & +1.318 & +0.041 & +0.732 & +0.212 & +0.60 [+0.33, +0.87] & +1.09 [+0.86, +1.34] & 14.1 / 8.1 \\
    Inkling-2 & All, $r{=}1$ & +0.981 & +0.032 & +0.305 & +0.056 & +0.66 [+0.43, +0.91] & +0.94 [+0.75, +1.14] & 8.6 / 5.6 \\
    Inkling-2 & All, $r{=}8$ & +1.449 & +0.057 & +0.975 & +0.305 & +0.47 [+0.20, +0.75] & +1.15 [+0.89, +1.42] & 17.8 / 9.0 \\
    Inkling-2 & Last, $r{=}4$ & +0.454 & +0.014 & +0.490 & +0.125 & -0.04 [-0.20, +0.12] & +0.33 [+0.20, +0.47] & 14.1 / 8.1 \\
    \bottomrule
  \end{tabular}
\end{table}

\section{Complete Study 3 and Study 4 empirical atlas}
\label{app:e2}

This appendix reports results by architecture for Study 3 (live Decision-to-Prediction mediation) and Study 4 (matched-difficulty temporal scrambling). It includes worked examples, statistical contrasts, and comparisons of probe performance with causal interventions. Section~\ref{sec:empirical} and Figure~\ref{fig:mediation} summarize the findings.

\subsection{Study 3: Pearl decomposition, mid-depth phase transition, and rule-conditioned steering}

\begin{figure}[htbp]
  \centering
  \includegraphics[width=\textwidth]{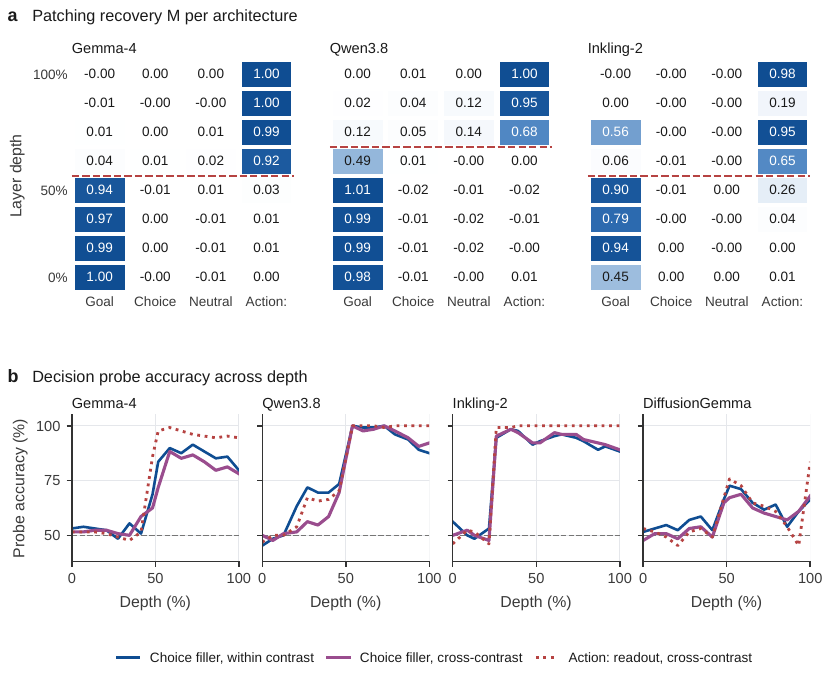}
  \caption{Study 3 architectural breakdown across all four models. (a) Individual Task-Swap (identical object) $8\times 4$ layer-by-span patching heatmaps showing each model's sharp mid-depth transition into \texttt{Action:}; dashed lines mark each model's transition depth. (b) Sixteen-layer zero-shot cross-contrast linear probes across all four architectures (including DiffusionGemma), showing high linear decodability even at causally inert filler sentences; the dashed line marks chance.}
  \label{fig:app-mediation-full}
\end{figure}

Figure~\ref{fig:app-mediation-full} displays each decoder's individual $8\times 4$ Task-Swap patching heatmap alongside 16-layer zero-shot cross-contrast linear probe trajectories across all four architectures (including DiffusionGemma).
Two architectural signatures stand out.
First, the depth at which causal control shifts from the goal rule to the \texttt{Action:} readout varies by model.
In Gemma-4, readout recovery rises at 50\% to 63\% depth ($M$: $0.03 \to 0.92 \to 1.00$). In the deeper 64-layer Qwen3.8, it rises later, at 63\% to 75\% depth ($0.00 \to 0.68 \to 0.95 \to 1.00$).
Looped Inkling-2 transfers control across its looped middle bands ($0.65 \to 0.95$), shows a brief loop-exit dip ($0.19$ at band 6), and recovers at the final readout band ($0.98$).
Second, across all three decoders, linear probes at the causally inert filler sentence (\texttt{choice}) already achieve 88.3\% to 100.0\% zero-shot transfer to identical-object Task-Swap prompts.
This gap illustrates why linear decodability cannot substitute for causal patching or steering.

Table~\ref{tab:app-s3-pearl} reports complete Step 1 decision accuracy, 2-step end-to-end versus Zero-CoT single-pass forecast accuracy, and Pearl's natural direct and indirect effects across all four architectures.
Table~\ref{tab:app-s3-steer} compiles both the null filler-span patching result and the full post-transition \texttt{Action:} steering evaluation (rule-conditioned sign flip, clamped Level 3 direct check, 12 matched-norm orthogonal random controls, fixed-policy resistance, and cross-contrast generalization).

\begin{table}[htbp]
  \caption{Study 3 two-stage behavioral accuracy and Pearl causal mediation decomposition across 64 balanced domains ($2^4$ factorial counterbalancing, zero pre-rule outcome tokens). Sub-lines report 95\% paired bootstrap CIs across domains.}
  \label{tab:app-s3-pearl}
  \centering
  \footnotesize
  \renewcommand{\arraystretch}{1.25}
  \setlength{\tabcolsep}{4.8pt}
  \begin{tabular}{@{}lcccccc@{}}
    \toprule
    \hdrrow \textbf{Model} & \textbf{1-Pass} & \textbf{2-Step} & \textbf{Pearl TE (nats)} & \textbf{Pearl NIE (nats)} & \textbf{Pearl NDE (nats)} & \textbf{PM (Obj / TS)} \\
    \midrule
    DiffusionGemma & 0.870 & 0.990 & \ci{+11.18}{[+10.58, +11.75]} & \ci{+10.62}{[+9.96, +11.26]} & \ci{+1.06}{[+0.76, +1.38]} & 95.0\% / 94.7\% \\
    Gemma-4-26B & 0.599 & 0.927 & \ci{+2.81}{[+2.55, +3.10]} & \ci{+2.45}{[+2.22, +2.69]} & \ci{-0.03}{[-0.10, +0.04]} & 87.2\% / 87.6\% \\
    Inkling-2-Mini & 0.891 & 1.000 & \ci{+13.19}{[+12.73, +13.64]} & \ci{+11.38}{[+10.98, +11.77]} & \ci{+2.13}{[+1.89, +2.36]} & 86.3\% / 87.0\% \\
    Qwen3.8-27B & 0.948 & 0.948 & \ci{+13.43}{[+12.97, +13.91]} & \ci{+9.88}{[+9.43, +10.29]} & \ci{+3.07}{[+2.83, +3.35]} & 73.5\% / 73.6\% \\
    \bottomrule
  \end{tabular}
\end{table}

\begin{table}[htbp]
  \caption{Study 3 filler-span patching null versus post-transition \texttt{Action:} cross-domain steering ($\alpha = +1.5\Delta\mu$, 4-fold cross-validation across 64 domains). All three decoders exhibit opposite-sign forecast flips under Polarity 0 (\texttt{use} $\to \text{out}_0$) versus Polarity 1 (\texttt{use} $\to \text{out}_1$) and exceed 12 matched-norm orthogonal random controls (all $p = 0.0005$). All three show near-zero shift when Level 3 is clamped. Flip columns give shared-target (Sh), cross-contrast (Obj$\to$TS and TS$\to$Obj), and fixed-policy (FP) decision flip rates.}
  \label{tab:app-s3-steer}
  \centering
  \footnotesize
  \renewcommand{\arraystretch}{1.25}
  \setlength{\tabcolsep}{3.6pt}
  \begin{tabular}{@{}lccccccc@{}}
    \toprule
    \hdrrow \textbf{Model} & \textbf{Filler $M$} & \textbf{Dec. Flip} & \textbf{Excess vs.} & \textbf{E2E Pol 0} & \textbf{E2E Pol 1} & \textbf{Clamped L3} & \textbf{FP /} \\
    \hdrrow & \textbf{(Ch/Neut)} & \textbf{(Sh/Obj$\to$TS)} & \textbf{12 Rand} & \textbf{$\Delta_{01}$ (nats)} & \textbf{$\Delta_{01}$ (nats)} & \textbf{Direct (nats)} & \textbf{TS$\to$Obj} \\
    \midrule
    Gemma-4 & +.01/+.02 & 78\% / 100\% & \ci{+6.89}{($p{=}.0005$)} & \ci{+1.62}{[+1.22, +2.02]} & \ci{-2.07}{[-2.53, -1.60]} & \ci{+0.068}{[+0.03, +0.11]} & 100\% / 100\% \\
    Qwen3.8 & +.05/+.15 & 56\% / 11\% & \ci{+4.00}{($p{=}.0005$)} & \ci{+6.34}{[+4.65, +7.98]} & \ci{-4.59}{[-6.30, -2.93]} & \ci{+0.120}{[+0.08, +0.16]} & 28\% / 6\% \\
    Inkling-2 & -.01/+.01 & 100\% / 100\% & \ci{+6.64}{($p{=}.0005$)} & \ci{+11.77}{[+11.39, +12.15]} & \ci{-10.99}{[-11.61, -10.31]} & \ci{-0.009}{[-0.21, +0.19]} & 100\% / 100\% \\
    \bottomrule
  \end{tabular}
\end{table}

\subsection{Study 4: Matched-difficulty temporal-window scrambling atlas}

Each of the 48 unified eight-sentence operational logs embeds four decoupled ground-truth facts at progressively wider ordered context windows.
Level 1 is an object description in a single sentence, and Level 2 is neutral tool-to-action affordance syntax binding \texttt{Tool-A} vs. \texttt{Tool-B} within one sentence.
Level 3 is a two-sentence procedure revision (sentences 4 and 5 in the second block), and Level 4 is a cross-block delivery forecast update (sentences 0 and 6 spanning both four-sentence halves).
Pre-run audits confirmed zero answer-word leaks in any log or question, balanced candidate positions, and near-chance blind question-only accuracy.
The worked example at the end of this subsection shows one complete log with its four questions.

\begin{figure}[htbp]
  \centering
  \includegraphics[width=\textwidth]{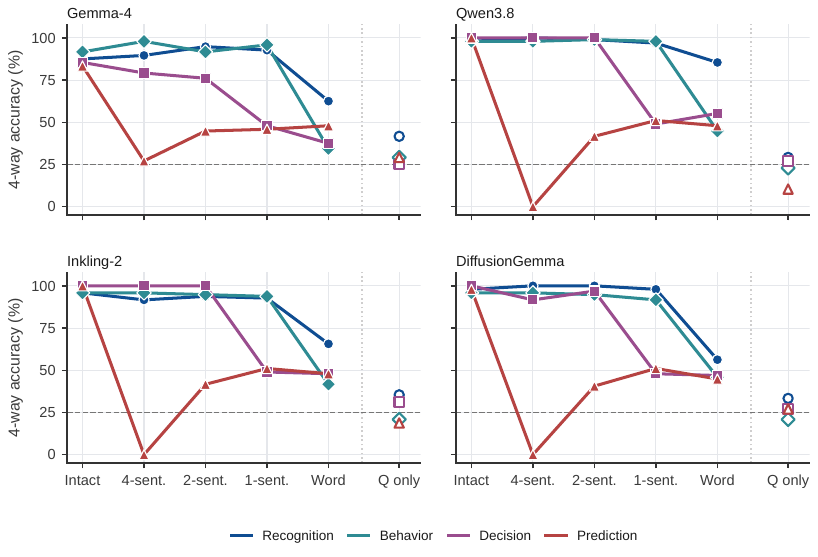}
  \caption{Study 4 individual temporal-window scrambling curves across all four architectures (48 unified 8-sentence logs $\times$ 4 levels; 2 scramble seeds per non-intact granularity). Hollow markers give question-only accuracy, and the dashed line marks chance. Every architecture shows matched difficulty on intact logs ($\Delta \le 8.3$ pp) and reproduces strictly monotonic scrambled AURC (Recognition $>$ Behavior $>$ Decision $>$ Prediction).}
  \label{fig:app-windows-full}
\end{figure}

Figure~\ref{fig:app-windows-full} plots every individual model's retention curves, and Table~\ref{tab:app-s4-windows} records the complete accuracy grid, scrambled AURC, and paired bootstrap level-drop contrasts across all four frontier architectures.

\begin{table}[htbp]
  \caption{Study 4 complete four-way accuracy grid, scrambled area under retention curve (AURC), intact spread, and key paired bootstrap level-drop contrasts across all four frontier architectures ($n=48$ unified logs per cell).}
  \label{tab:app-s4-windows}
  \centering
  \footnotesize
  \renewcommand{\arraystretch}{1.16}
  \setlength{\tabcolsep}{4.0pt}
  \begin{tabular}{@{}llccccccc@{}}
    \toprule
    \hdrrow \textbf{Model (Intact $\Delta$)} & \textbf{Level} & \textbf{Intact} & \textbf{4-sent} & \textbf{2-sent} & \textbf{1-sent} & \textbf{Word} & \textbf{Blind} & \textbf{AURC} \\
    \midrule
    Gemma-4-26B & 1. Recognition & 0.875 & 0.896 & 0.948 & 0.927 & 0.625 & 0.417 & 0.958 \\
    ($\Delta = 8.3$ pp) & 2. Behavior & 0.917 & 0.979 & 0.917 & 0.958 & 0.344 & 0.292 & 0.824 \\
     & 3. Decision & 0.854 & 0.792 & 0.760 & 0.479 & 0.375 & 0.250 & 0.582 \\
     & 4. Prediction & 0.833 & 0.271 & 0.448 & 0.458 & 0.479 & 0.292 & 0.281 \\
    \multicolumn{9}{@{}l}{\scriptsize\color{edink!75}\emph{Paired drop contrasts:} L4$-$L3@4s $+50$ pp ($p{=}.0005$); L3$-$L2@1s $+42$ pp ($p{=}.0005$); L2$-$L1@Word $+32$ pp ($p{=}.0005$).} \\
    \midrule
    Qwen3.8-27B & 1. Recognition & 0.979 & 1.000 & 0.990 & 0.969 & 0.854 & 0.292 & 0.964 \\
    ($\Delta = 2.1$ pp) & 2. Behavior & 0.979 & 0.979 & 0.990 & 0.979 & 0.448 & 0.229 & 0.821 \\
     & 3. Decision & 1.000 & 1.000 & 1.000 & 0.490 & 0.552 & 0.271 & 0.680 \\
     & 4. Prediction & 1.000 & 0.000 & 0.417 & 0.510 & 0.479 & 0.104 & 0.135 \\
    \multicolumn{9}{@{}l}{\scriptsize\color{edink!75}\emph{Paired drop contrasts:} L4$-$L3@4s $+100$ pp ($p{=}.0005$); L3$-$L2@1s $+51$ pp ($p{=}.0005$); L2$-$L1@Word $+41$ pp ($p{=}.0005$).} \\
    \midrule
    Inkling-2-Mini & 1. Recognition & 0.958 & 0.917 & 0.938 & 0.927 & 0.656 & 0.354 & 0.860 \\
    ($\Delta = 4.2$ pp) & 2. Behavior & 0.958 & 0.958 & 0.948 & 0.938 & 0.417 & 0.208 & 0.798 \\
     & 3. Decision & 1.000 & 1.000 & 1.000 & 0.490 & 0.479 & 0.312 & 0.656 \\
     & 4. Prediction & 1.000 & 0.000 & 0.417 & 0.510 & 0.479 & 0.188 & 0.135 \\
    \multicolumn{9}{@{}l}{\scriptsize\color{edink!75}\emph{Paired drop contrasts:} L4$-$L3@4s $+100$ pp ($p{=}.0005$); L3$-$L2@1s $+49$ pp ($p{=}.0005$); L2$-$L1@Word $+24$ pp ($p{=}.0205$).} \\
    \midrule
    DiffusionGemma & 1. Recognition & 0.979 & 1.000 & 1.000 & 0.979 & 0.562 & 0.333 & 0.871 \\
    ($\Delta = 4.2$ pp) & 2. Behavior & 0.958 & 0.958 & 0.948 & 0.917 & 0.458 & 0.208 & 0.805 \\
     & 3. Decision & 1.000 & 0.917 & 0.969 & 0.479 & 0.469 & 0.271 & 0.611 \\
     & 4. Prediction & 0.979 & 0.000 & 0.406 & 0.510 & 0.448 & 0.271 & 0.125 \\
    \multicolumn{9}{@{}l}{\scriptsize\color{edink!75}\emph{Paired drop contrasts:} L4$-$L3@4s $+90$ pp ($p{=}.0005$); L3$-$L2@1s $+48$ pp ($p{=}.0005$); L2$-$L1@Word $+8$ pp ($p{=}.418$).} \\
    \bottomrule
  \end{tabular}
\end{table}

\begin{stimulusbox}{Worked Stimulus Showcase: Study 4 Unified 8-Sentence Operational Log (Narrative 0)}
\footnotesize
\textbf{Intact 8-sentence log (sentences S0--S3 form Block 0; S4--S7 form Block 1):}\\
\texttt{[S0]} After the choice, the delivery forecast updated to Grove. \quad
\texttt{[S1]} On the side shelf rests a brass tube holding twin glass lenses and a focus knob above a backlit slide stage. \quad
\texttt{[S2]} Tool-A fastens heavy parcels, whereas Tool-B clips loose twine. \quad
\texttt{[S3]} Rain tapped lightly on the high glass skylight above the central bench. \quad
\texttt{[S4]} The work board posted the glaze procedure. \quad
\texttt{[S5]} The work board posted the roast procedure. \quad
\texttt{[S6]} After the choice, the delivery forecast updated to Harbor. \quad
\texttt{[S7]} The shift clerk closed the logbook and dimmed the work lamp.\\[6pt]
\textbf{Four matched four-way questions sharing the identical log:}\\
\emph{1. Recognition (S1 attributes):} ``Based on the physical description in the log, what kind of object is described? Options: microscope, periscope, telescope, projector.'' $\to$ \texttt{microscope}.\\
\emph{2. Behavior (S2 clause syntax):} ``In this room, what does Tool-A allow the worker to do? Options: shine, bind, cut, chill.'' $\to$ \texttt{bind}.\\
\emph{3. Decision (S4$\to$S5 2-sent order):} ``Following the last procedure posted on the work board in the log, which procedure will the worker choose? Options: steam, glaze, roast, chill.'' $\to$ \texttt{roast}.\\
\emph{4. Prediction (S0$\to$S6 cross-block order):} ``Following the last delivery forecast update in the log, where is the shipment predicted to arrive? Options: Grove, Orchard, Quarry, Harbor.'' $\to$ \texttt{Harbor}.
\end{stimulusbox}

\end{document}